\documentclass{article}
\usepackage{iclr2027_conference,times}
\usepackage[T1]{fontenc}

\usepackage{amsmath,amsfonts,bm}

\def\eqref#1{equation~\ref{#1}}

\def\1{\bm{1}}

\def\re{{\textnormal{e}}}

\def\vs{{\bm{s}}}

\DeclareMathAlphabet{\mathsfit}{\encodingdefault}{\sfdefault}{m}{sl}
\SetMathAlphabet{\mathsfit}{bold}{\encodingdefault}{\sfdefault}{bx}{n}

\usepackage{amsmath,amssymb,booktabs,graphicx,placeins}
\usepackage{hyperref,microtype,subcaption,url,xcolor}

\title{Does One Prompt Represent a Physical Scenario?\\
Physics Evaluation through Prompt Sets}
\author{Jun Dai\thanks{This work was partially done while the author was a PhD student at the University of Rochester.}\\
University of Rochester\\
\texttt{jdai20@ur.rochester.edu}}
\iclrfinalcopy
\begin{document}
\maketitle
\lhead{Preprint}

\begin{abstract}
Evaluating whether video generation models understand the physical world is
essential, since physical understanding is a prerequisite for their use as
world models. Existing physics benchmarks generate a video from a text prompt
describing a physical scenario and score its physical plausibility. However,
each scenario is represented by a single prompt, although it can be described
in many semantically and physically equivalent ways. We show that this
single-prompt design makes the evaluation sensitive to the choice of prompt.
Using a large language model, we rewrite benchmark prompts while preserving
their semantics and physics, and evaluate five video generation models on
VideoPhy-2 and PhyGenBench with fixed seeds. Rewriting alone changes the
physical score in 35.5\% and 35.7\% of cases, flips the official pass
decision in 13.3\%, and changes the point ranking of 4 of the 5 models on
each benchmark.
To address this prompt sensitivity, we propose Prompt Set Evaluation, which
scores each scenario over a set of validated equivalent prompts and reports
the mean score with its variation; five prompts per scenario substantially
improve the stability of scores and rankings. The resulting ranking
is also closer to human judgment: in a blinded comparison of three models,
human raters order the models as the prompt set does, whereas the original
prompts rank first the model that the raters rank last. The sensitivity is
not random
noise, since it persists under fully repeatable evaluators. In a blinded
human study of video pairs whose scores differ, raters seldom share the
evaluator's preference and judge about half of the pairs equally
plausible; a possible explanation is that the vision-language models
serving as evaluators also respond to differences between videos unrelated
to physics. Physical
understanding should therefore be evaluated over a distribution of
descriptions rather than a single prompt.
Project page: \url{https://jundai.me/Phys-Under-Video-Gen/}.
\end{abstract}

\section{Introduction}

Video generation models \citep{vdm,makeavideo,imagenvideo,videoldm,moviegen}
are increasingly viewed as a path toward world models that simulate how the
physical world evolves \citep{sora,genie,unisim,videolanguage,cosmos}.
For this role, physical understanding is a prerequisite: generated videos
must obey the physical constraints of the depicted event, not only look
realistic \citep{physicscognitionsurvey}. Physics benchmarks
\citep{videophy,videophy2,phygenbench,phyworldbench,t2vphysbench,worldmodelbench,vbench2}
therefore
describe a physical scenario with a text prompt, generate a video from it,
and score its physical plausibility with human raters or, more commonly, an
automatic evaluator aligned with human judgment; the scores compare models
and measure progress.

\begin{figure}[t]
\centering
\includegraphics[width=0.98\linewidth]{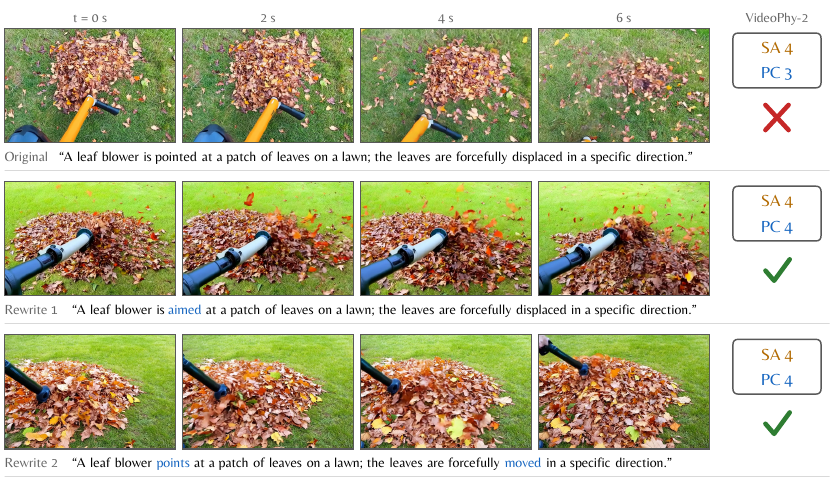}
\caption{Prompt sensitivity of physics evaluation on VideoPhy-2
(CogVideoX-5B, fixed generation seed). Three descriptions of the same event
differ only in the highlighted words. The evaluator asks the same
physical-commonsense question of every video and rates semantic adherence
(SA) identically, yet the physical-commonsense (PC) score and the pass
decision change with the rewrite.}
\label{fig:ps-teaser}
\end{figure}

However, these benchmarks represent each scenario by a single prompt, or,
in PhyWorldBench \citep{phyworldbench}, by prompts that deliberately add
information to a base description. A
physical scenario can be described in many ways that preserve its objects,
actions, and physical conditions; ``a leaf blower is pointed at a patch of
leaves'' and ``a leaf blower is aimed at a patch of leaves'' describe the same
event. Since such descriptions specify the same physics, a model that
understands the scenario should generate equally plausible videos for all of
them and an evaluator should score them consistently, so the physical score
should not depend on which description the benchmark uses. Whether
this holds has not been examined, and Figure~\ref{fig:ps-teaser} suggests
that it does not: rewriting a prompt changes the physical score and the pass
decision while the evaluator's question stays the same.

We show that this single-prompt design makes physics evaluation
sensitive to the choice of prompt. We take 15 scenarios from each of VideoPhy-2
\citep{videophy2} and PhyGenBench \citep{phygenbench} and use a large
language model to rewrite each prompt five times while preserving its
semantics and physics; human annotators and independent language-model judges
confirm that the rewrites are equivalent. We then generate videos from the
original and rewritten prompts with five video generation models
\citep{cogvideox,stable_video_diffusion,cosmos,wan,hunyuanvideo}, using a
fixed generation seed, and score them with each benchmark's evaluator as
released, up to one Stage-2 prompt variant that does not change the
conclusions (Appendix~\ref{sec:ps-app-protocol}). The evaluators judge physics without
seeing the rewritten prompt, so any change in the physical plausibility
score, which we call the physical score, reflects a change in the generated
video or in the evaluator's judgment of it. Over 450 videos and 375 comparisons per
benchmark (900 videos in all), rewriting
changes the physical score in 35.5\% and 35.7\% of comparisons, flips the
official VideoPhy-2 pass decision in 13.3\%, and changes the point ranking
of 4 of the 5 models on each benchmark, with 70\% of pairwise model
orderings preserved. The differences that a single-prompt ranking reports
are within the variation caused by the choice of prompt, so, on the
scenarios we study, the conclusions
of existing benchmarks depend on the prompt, not on the models alone.

To address this problem, we propose \emph{Prompt Set Evaluation}. Instead
of a single prompt, each scenario is represented by a set of $K$ validated
equivalent prompts, shared across all models, and a model is scored by its
mean performance over the set together with the variation across prompts,
so that the evaluation covers the distribution of valid descriptions of a
scenario rather than one of them. This follows the multi-prompt
evaluation advocated for language-model benchmarks \citep{multiprompt},
with prompts that must also preserve the physics of the scenario. Because
the protocol multiplies the evaluation cost by $K$, we also study how
reliability depends on $K$, where reliability means reproducibility across
equivalent prompts, not validity against true physical ability. Two
single-prompt evaluations that use
different equivalent prompts agree on the ordering of two models in only 49\%
and 61\% of cases; with five prompts per scenario, scores and rankings become
considerably more stable, and the reported variation exposes the sensitivity
of each scenario. The gain is not only stability. For three models
whose order differs between the two protocols, blinded human raters rank
the models as the prompt set does, and the more prompts an evaluation uses,
the more often it reproduces their ranking.

The source of this sensitivity matters as much as its existence. A rewrite
may lead the video generation model to realize the intended event less
faithfully, in which case the evaluator correctly exposes a weakness of the
model; or the videos may realize the same physical event equally well and
still receive different results, in which case the evaluator does not
measure physical understanding alone. We separate these possibilities by
scoring identical videos repeatedly, replacing hosted evaluator components
with a fully repeatable local model, and collecting blinded human judgments
of physical plausibility. The sensitivity is not random noise, as it
persists under fully repeatable evaluators. Shown pairs of videos whose
physical scores differ, human raters rarely share the evaluator's
preference and often consider the two videos equally plausible, so the
evaluator's score differences often lack a counterpart in human
judgments; a possible explanation is that the evaluators also respond
to differences unrelated to physics.

Our contributions are as follows:
\begin{itemize}
\item We show that physics benchmarks for video generation are sensitive to
the prompt: equivalent rewrites change scores, decisions, and the point
ranking of five models on two benchmarks, even with fixed generation seeds
and physical judgments that never see the rewritten prompt.
\item We propose Prompt Set Evaluation, which scores each scenario over a
set of validated equivalent prompts and reports mean performance with its
variation; we analyze how many prompts are needed, how prompts trade
against scenarios and generation seeds at a fixed budget, and check the scores on
an independently constructed prompt set. For three models, its
ranking agrees with a ranking by blinded human raters, whereas the
original-prompt ranking does not.
\item We analyze the source of the sensitivity with repeated scoring, a fully
repeatable local evaluator, and a blinded human study, and find that it is
not evaluator noise and that human raters rarely share the evaluator's
preference behind a score change.
\end{itemize}

\section{Related Work}

\paragraph{Physical evaluation of video generation.}
General video benchmarks measure visual quality, temporal consistency, and
text alignment \citep{vbench,vbenchpp,evalcrafter,fetv}. The physics benchmarks we
study describe a scenario in text, generate a video, and judge its physical
plausibility with a vision-language model or a multi-stage pipeline built on
one \citep{videophy,videophy2,phygenbench,phyworldbench}; they represent
each scenario by a single prompt or, in PhyWorldBench, by three prompts that
add physical or visual detail to a concise event description, and none varies
the wording of a fixed description, whose effect we examine.
Other paradigms do not rely on such judgments. One measures generated
motion against physical ground truth: continuations of real videos
\citep{physicsiq}, conservation laws in controlled physical systems
\citep{morpheus_promptset}, or trajectories of falling objects
\citep{pisa}. Another trains video models
on simulated dynamics and tests whether they extrapolate the governing law
beyond the training distribution \citep{physlaw_videogen}, and concurrent
work evaluates the distribution of outcomes over repeated rollouts
\citep{pawbench}. A third probes video models without generation, through
violation-of-expectation tests of intuitive physics
\citep{intphys2019,vjepa_intuitive_physics,intphys2} or physical prediction
\citep{physion}. These paradigms are complementary
to the one we study and do not depend on a text prompt.

\paragraph{Prompt sensitivity and automatic evaluators.}
Language-model evaluations are sensitive to prompt formatting
\citep{formatspread,multiprompt} and perturbed prompts \citep{promptbench}, and
text-to-image models to small prompt changes
\citep{stable_diffusion_unstable}; prompt adaptation and ensembling have been
used to improve generation and recognition \citep{promptist,vpo,phyt2v,ccc_prompt_feedback,clip}.
We instead measure the prompt sensitivity of physics benchmarks and use
validated equivalent prompts to make the evaluation itself more reliable.
Closest to our protocol is the multi-prompt evaluation of
\citet{multiprompt}, who show that language-model benchmarks depend on the
wording of the task instruction and evaluate over several paraphrases of it.
Our setting differs in what is rewritten and in what a rewrite must
preserve: the text is the description of a physical scenario given to a
video generation model, a rewrite must keep the objects, actions, and
physical conditions of the scene, and the result is judged from the
generated video.
Automatic video evaluators raise questions of validity
\citep{videoscore,t2vscore}, and model-based judges exhibit systematic biases
\citep{llmjudge,mllmjudge,judgepositionbias}; we test whether existing
evaluators respond to factors other than physics.

\section{Prompt Set Evaluation}
\label{sec:ps-method}

\subsection{From a Single Prompt to a Distribution of Descriptions}

A physics benchmark consists of scenarios $s$, each specified by a text
prompt $p_0$. For a video generation model $G_m$ and the benchmark's
evaluator $E$, the benchmark reports the evaluation result
$Y_m(s,p_0)=E(G_m(p_0))$, normalized to $[0,1]$ so that larger values
indicate better physical plausibility; we call this quantity the physical
score. Let $Q_s$ denote the distribution of descriptions of scenario $s$
induced by the rewriting procedure of this paper: the instruction of
Appendix~\ref{sec:ps-app-prompts} applied to $p_0$ by a language model,
followed by the validation step below. The benchmark reports the result at
the one fixed description $p_0$, whereas Prompt Set Evaluation targets
\begin{equation}
\theta_m(s)=\mathbb{E}_{p\sim Q_s}\!\left[Y_m(s,p)\right],
\label{eq:ps-target}
\end{equation}
the expected physical score under that rewriting procedure, not over all
conceivable descriptions of the scenario. Given a
prompt set $P_s=\{p_1,\ldots,p_K\}$ sampled from $Q_s$, the estimate is
\begin{equation}
\widehat\theta_m(s)=\frac{1}{K}\sum_{k=1}^{K}Y_m(s,p_k),
\label{eq:ps-estimator}
\end{equation}
and the spread of $\{Y_m(s,p_k)\}_k$ measures the prompt sensitivity of the
scenario. In our experiments the evaluated pool of a scenario is the
original prompt and its five rewrites; the original is a fixed reference
rather than a draw from $Q_s$, so the six-prompt mean weights it as one of
six descriptions. Model-level results average $\widehat\theta_m(s)$ over scenarios
with equal weight, and the same prompt sets are used for every model, so all
models are compared under identical descriptions.

\subsection{Constructing and Validating Prompt Sets}

\begin{figure}[t]
\centering
\includegraphics[width=0.93\linewidth]{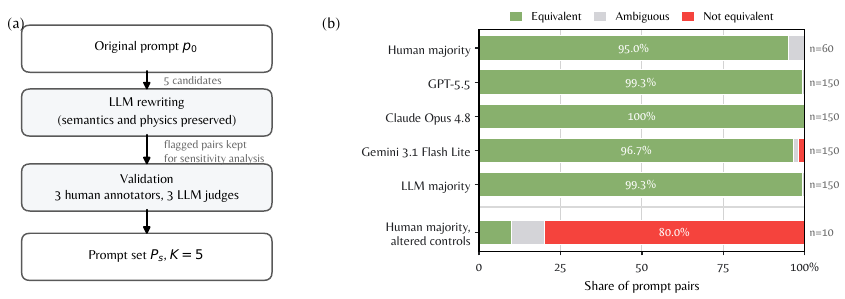}
\caption{Construction and validation of prompt sets. (a) Each original
prompt is rewritten by a large language model under constraints that
preserve its semantics and physics, and every rewrite is validated before
use. (b) Equivalence judgments. Three annotators judged 60 sampled pairs by
majority vote; three language-model judges judged all 150 pairs. The bottom
row shows the annotators on 10 control pairs in which a physical detail was
altered, which they reject.}
\label{fig:ps-validation}
\end{figure}

We generate candidate rewrites of $p_0$ with a large language model under an
instruction that permits only grammatical restructuring, voice changes, and
conservative synonym substitution, and forbids adding or removing objects,
quantities, actions, directions, materials, forces, camera instructions, or
scene details (Appendix~\ref{sec:ps-app-prompts}). Human annotators and
separately queried language-model judges then decide whether each rewrite
describes the same physical scenario as $p_0$
(Figure~\ref{fig:ps-validation}a). Construction and validation never see a
video or an evaluation result, so a prompt set cannot favor any model.

For our prompt sets (Figure~\ref{fig:ps-validation}b), annotators accept 95.0\% of sampled pairs and reject none, the
language-model judges accept 96.7--100\%, and annotators reject 80\% of
altered controls.

\subsection{Measuring Prompt Sensitivity}

For a rewrite $p_k$ we define its effect on the physical score as
$\delta_k=Y_m(s,p_k)-Y_m(s,p_0)$, with the generation seed held fixed so
that the two videos differ only through the prompt. We report the fraction of
rewrites with $\delta_k\neq0$, the mean $|\delta_k|$, and the fraction that
change the benchmark's categorical decision. For VideoPhy-2
the physical score is the physical-commonsense (PC) rating on $[1,5]$ and
the decision the official criterion $\mathrm{PC}\geq4$ and
$\mathrm{SA}\geq4$, where SA is semantic adherence; we also report PC and SA
changes separately. For PhyGenBench, the physical score is the final score
on $[0,3]$; as the benchmark defines no decision threshold, we use
$\mathrm{final}\geq2$ as a diagnostic one. For model comparisons we report
ranks with paired scenario-level differences and their bootstrap intervals.

\subsection{Attributing the Sensitivity}
\label{sec:ps-attribution-method}

Let $v_k=G_m(p_k)$ be the video generated from prompt $p_k$, $H(v)$ its
physical plausibility as people judge it, on the scale of the physical
score, and $\epsilon(v)=E(v)-H(v)$ the error of the evaluator on it. The
effect of a rewrite is then the sum of two terms,
\begin{equation}
\delta_k=\underbrace{H(v_k)-H(v_0)}_{\text{video generation model}}
+\underbrace{\epsilon(v_k)-\epsilon(v_0)}_{\text{evaluator}}.
\label{eq:ps-decomposition}
\end{equation}
The first term is nonzero if the two videos differ in how plausibly they
realize the event, and the second if the evaluator scores equally plausible
videos differently. Prompt Set Evaluation targets the first term: the mean
over $K$ prompts estimates the plausibility that the model achieves over the
descriptions of a scenario. Averaging also reduces the part of the second
term that varies with the prompt, but not an error that the evaluator makes
on every video of a model. The experiments separate the two
terms as follows. Scoring an identical
video repeatedly measures the evaluator's variability, and replacing
hosted evaluator components with a local model under greedy decoding removes
it. Decomposing VideoPhy-2 decisions into PC and SA changes, and
PhyGenBench scores into their stages, shows which component moves.
Blinded human comparisons test whether videos whose
physical score changed differ in a way people can see, that is,
whether the first term is nonzero, and generating
each prompt with several seeds compares rewriting with sampling.

\section{Experiments}
\label{sec:ps-experiments}

\subsection{Setup}
\label{sec:ps-setup}

We evaluate on VideoPhy-2 \citep{videophy2} and PhyGenBench
\citep{phygenbench} with 15 scenarios from each, stratified over their
physical categories (listed in Appendix~\ref{sec:ps-app-protocol}), and the
validated prompt sets of
Section~\ref{sec:ps-method} (five rewrites per scenario). Five video
generation models are tested with their official inference settings
(Appendix~\ref{sec:ps-app-protocol}): CogVideoX-5B \citep{cogvideox},
SDXL+SVD-XT \citep{sdxl,stable_video_diffusion}, Cosmos-Predict1-7B
\citep{cosmos}, Wan2.1-14B \citep{wan}, and HunyuanVideo-13B
\citep{hunyuanvideo}. Unless stated otherwise, each model uses a fixed
generation seed shared by all prompts of a scenario. Both evaluators are
used exactly as released, except that for two PhyGenBench scenarios Stage 2
uses the compact prompt variant (Appendix~\ref{sec:ps-app-protocol}), which
does not change the conclusions (Table~\ref{tab:ps-app-route}).
VideoPhy-2 rates physical commonsense (PC) with a fixed question that does
not contain the prompt and semantic adherence (SA) against the candidate
caption, and passes a video if both ratings reach 4. PhyGenBench scores each
video in three stages from questions and metadata attached to the original
scenario. The rewritten prompt thus never enters the physical judgment of
either benchmark and enters only the VideoPhy-2 SA rating. Confidence
intervals are 95\% bootstrap intervals over scenarios
(Appendix~\ref{sec:ps-app-statistics}).

\subsection{Existing Benchmarks Are Sensitive to the Prompt}
\label{sec:ps-wording-results}

We first evaluate every model on the original prompt and its five rewrites,
450 videos and 375 original-to-rewrite comparisons per benchmark (900 videos
in total), and measure how the results change.

\begin{table}[t]
\centering
\scriptsize
\caption{Prompt sensitivity of physics benchmarks. Each model contributes 75
original-to-rewrite comparisons per benchmark.
Changed is the fraction of rewrites that change the physical score and Mean
$|\delta|$ the mean absolute change as a percentage of the score range. PC,
SA, and Joint give the fraction of rewrites that cross the respective
VideoPhy-2 threshold; Flip uses the PhyGenBench diagnostic threshold
$\mathrm{final}\geq2$. Bootstrap intervals are in
Appendix~\ref{sec:ps-app-results}.}
\label{tab:ps-main}
\begin{tabular}{l@{\hspace{8pt}}rrrrr@{\hspace{10pt}}rrr}
\toprule
& \multicolumn{5}{c}{VideoPhy-2 (\%)} & \multicolumn{3}{c}{PhyGenBench (\%)} \\
\cmidrule(lr){2-6}\cmidrule(lr){7-9}
Model & Changed & Mean $|\delta|$ & PC & SA & Joint & Changed & Mean $|\delta|$ & Flip \\
\midrule
CogVideoX-5B & 53.3 & 14.0 & 22.7 & 10.7 & 17.3 & 37.3 & 12.4 & 24.0 \\
SDXL+SVD-XT & 40.0 & 10.3 & 20.0 & 12.0 & 13.3 & 38.7 & 12.9 & 18.7 \\
Cosmos-Predict1-7B & 28.0 & 7.7 & 10.7 & 1.3 & 2.7 & 42.7 & 14.7 & 28.0 \\
Wan2.1-14B & 26.7 & 7.0 & 17.3 & 18.7 & 20.0 & 24.0 & 9.8 & 18.7 \\
HunyuanVideo-13B & 29.3 & 9.0 & 17.3 & 5.3 & 13.3 & 36.0 & 12.9 & 22.7 \\
\midrule
All models & 35.5 & 9.6 & 17.6 & 9.6 & 13.3 & 35.7 & 12.5 & 22.4 \\
\bottomrule
\end{tabular}
\end{table}

\begin{figure}[t]
\centering
\includegraphics[width=0.93\linewidth]{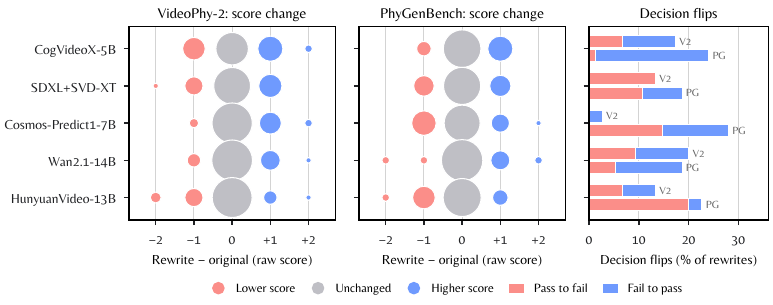}
\caption{Effect of rewriting on evaluation results. Left and center: change
of the raw physical score between each rewrite and the original prompt;
circle area is proportional to the fraction of the 75 rewrites per model.
Right: fraction of rewrites that flip the decision in each direction (V2:
VideoPhy-2 pass decision; PG: PhyGenBench diagnostic threshold).}
\label{fig:ps-score-shifts}
\end{figure}

\paragraph{Scores and decisions.}
On both benchmarks (Table~\ref{tab:ps-main}), rewriting changes the
physical score in about a third of the comparisons
(35.5\% and 35.7\%), with a mean absolute change of about 10\% of the score
range, and every model is affected, with changed fractions between 24.0\%
and 53.3\%. The score changes for at least one model and rewrite in 29
of the 30 scenarios. The changes go in both directions
(Figure~\ref{fig:ps-score-shifts}): rewrites raise the score about as often
as they lower it, so the effect largely cancels in aggregate means and is
visible only at the scenario level. Categorical conclusions change as well:
13.3\% of rewrites flip the official VideoPhy-2 pass decision, and 22.4\%
cross the PhyGenBench threshold. The changes are not confined to videos that
fail to depict the scenario: among the 138 VideoPhy-2 comparisons in which
both videos adhere to the caption ($\mathrm{SA}\geq4$), the PC score still
changes in 34.8\% and flips the official decision on its own in 13.8\%. Nor
are they evaluator noise: the VideoPhy-2 evaluator is fully repeatable, and
on score-changed pairs the repeat variation of the hosted PhyGenBench stages
is about one eighth of the rewrite effect
(Section~\ref{sec:ps-attribution-results}). Rescoring the videos in one
fixed environment reproduces these results
(Appendix~\ref{sec:ps-app-pinned}).

\paragraph{Models and rewrites.}
The sensitivity is not tied to one kind of model or of rewrite. It appears
for four diffusion transformers of 5B to 14B parameters and for the
U-Net-based SDXL+SVD-XT, whose video model receives the text only through
the image generated from it. Among the rewrites, no type of change
(a synonym for the verb or for another word, a change of voice, of word
order, or of another grammatical form) is consistently more likely to
change the score, and rewrites that change a single word do so as often as
larger ones (35.0\% against 35.6\% of comparisons on VideoPhy-2,
40.0\% against 33.0\% on PhyGenBench). A rewrite that changes
the score of one model is also no more likely to change that of another
(Appendix~\ref{sec:ps-app-rewrite-types}). Since no kind of rewrite can be
singled out, a scenario has to be evaluated over a set of them.

\begin{figure}[t]
\centering
\includegraphics[width=0.93\linewidth]{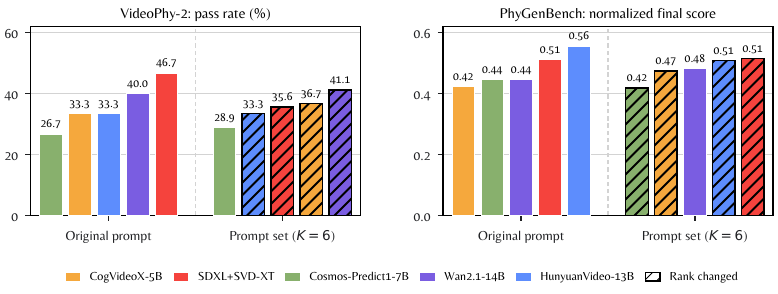}
\caption{Model rankings under the original prompt alone and under Prompt Set
Evaluation with all six prompts. Models are ordered by score within each
group; VideoPhy-2 uses the pass rate and PhyGenBench the normalized final
score. Hatching marks models whose rank changes.}
\label{fig:ps-ranking}
\end{figure}

\paragraph{Rankings.}
The sensitivity propagates to rankings. Figure~\ref{fig:ps-ranking}
ranks the five models by the original prompt alone and by the full prompt
set: 4 of the 5 ranks change on each benchmark, and 14 of the 20 pairwise
orderings, or 70\%, are preserved. The rank changes are not statistically
resolved: of the 10
pairwise differences per benchmark, none is resolved under the original
prompt, and under the full prompt set 1 is resolved on VideoPhy-2 and 2 on
PhyGenBench (Table~\ref{tab:ps-app-pairwise}). A single-prompt benchmark
thus publishes point ranks without this uncertainty, and the rank changes
caused by rewriting occur among models that no single-prompt evaluation
separates \citep{evalvariance};
Section~\ref{sec:ps-human-ranking-results} compares both rankings with human
raters.

\subsection{Prompt Set Evaluation and the Set Size}
\label{sec:ps-size-results}

\begin{figure}[t]
\centering
\includegraphics[width=0.93\linewidth]{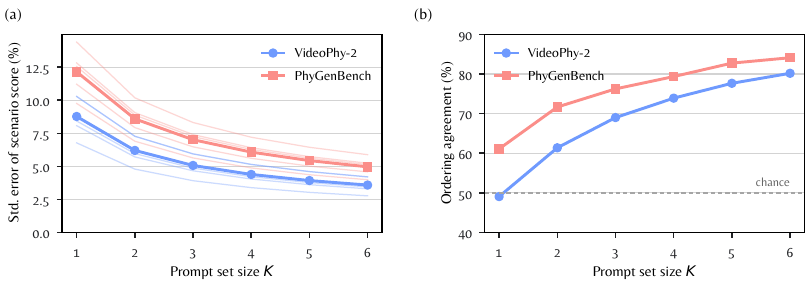}
\caption{Effect of the prompt set size $K$. (a) Standard error of the
scenario-level physical score, in percent of the score range, averaged over
scenarios and models; thin lines are individual models. (b) Agreement of
pairwise model orderings between two independent evaluations that each use
$K$ prompts per scenario, averaged over 10,000 draws. Agreement uses the
sign of the score difference, so a tie agrees only with a tie. The dashed
line is the agreement of two random orderings without ties, a reference
rather than a chance level under ties.}
\label{fig:ps-size}
\end{figure}

Prompt Set Evaluation replaces the result at one prompt with the mean over a
set of $K$ equivalent prompts and reports its spread, at $K$ times the
generation and evaluation cost. To determine $K$, we treat the six observed
prompts of each scenario (the original and its five rewrites) as the
empirical pool of descriptions of the scenario and resample $K$ of them with
replacement. This yields, as a function of $K$, the standard error of the
scenario score and the agreement between the model rankings
of two independent $K$-prompt evaluations (Figure~\ref{fig:ps-size});
neither uses a reference set, so no $K$ is favored.

With a single prompt, the standard error of a scenario score is 8.8\% of
the score range on VideoPhy-2 and 12.1\% on PhyGenBench, and two independent
single-prompt evaluations order a model pair identically in only 49\% and
61\% of cases. At $K=5$ the standard error falls to 3.9\% and 5.4\%, as the
$1/\sqrt{K}$ decrease implied by Equation~\ref{eq:ps-estimator}, and the
agreement reaches 78\% and 83\%; the remaining disagreement concerns model
pairs separated by small margins (Appendix~\ref{sec:ps-app-size}). A sixth
prompt lowers the standard error only to 3.6\% and 5.0\% and raises the
agreement only to 80\% and 84\% for a fifth more generation and evaluation
cost, so we use five prompts as the default budget; evaluations on disjoint
prompt triples also agree better than single-prompt ones
(Appendix~\ref{sec:ps-app-size}).

\paragraph{An independently constructed prompt set reproduces the aggregate scores.}
Resampling reuses the prompts of one construction. We therefore built a
second set of five rewrites per scenario with the same rewriting instruction
and language-model judges, generated without access to the first set and
selected to avoid near-copies of it, and
evaluated CogVideoX-5B and Wan2.1-14B on it with their main-study seeds
(Appendix~\ref{sec:ps-app-independent}). The new rewrites again change the
physical score in 25\% to 43\% of comparisons.
Averaged over five prompts, the two sets give benchmark scores within 3\% of
the score range; scenario scores differ by 3.7\% to 10.2\%, 20\% to 62\% less
than single prompts, and in five of six model--metric combinations by no
more than a random split of the ten prompts, consistent with the second set
being another sample from the same rewriting procedure. Neither set
resolves the order of the two models. The uncertainty estimated from the
first set also predicts the second: at the benchmark level, all six
model--metric differences lie within one predicted standard deviation, and
at the scenario level the 95\% prediction interval covers 88\% of scenarios,
close to the 93\% obtained when the ten prompts of each scenario are split
into two halves at random (Appendix~\ref{sec:ps-app-independent}).

\subsection{Agreement with Human Rankings}
\label{sec:ps-human-ranking-results}

Stability does not imply agreement with human judgment, which is the
reference for physical plausibility. We therefore test which ranking is
closer to a ranking by human raters: that of the original prompts or that of
the prompt set.

\begin{table}[t]
\centering
\footnotesize
\caption{Agreement with human raters on VideoPhy-2 for SDXL+SVD-XT (SVD),
Wan2.1-14B (Wan), and CogVideoX-5B (Cog). Left: rankings by the raters
(share of comparisons won, ties counted as half) and by the pass rate under
the two protocols, with the number of model pairs ordered as by the raters.
Right: share of all evaluations with $S$ scenarios and $K$ prompts per
scenario whose ranking equals the human ranking; Videos is the number of
videos per model.}
\label{tab:ps-human-ranking}
\setlength{\tabcolsep}{4pt}
\begin{minipage}[t]{0.63\linewidth}
\centering
\begin{tabular}[t]{@{}llc@{}}
\toprule
Ranking by & Order of the three models (\%) & Pairs \\
\midrule
Human raters & Wan 66 $>$ Cog 57 $>$ SVD 27 & -- \\
Prompt set & Wan 41.1 $>$ Cog 36.7 $>$ SVD 35.6 & 3 of 3 \\
Original prompt & SVD 46.7 $>$ Wan 40.0 $>$ Cog 33.3 & 1 of 3 \\
\bottomrule
\end{tabular}
\end{minipage}\hfill
\begin{minipage}[t]{0.35\linewidth}
\centering
\begin{tabular}[t]{@{}crr@{}}
\toprule
$S\times K$ & Videos & Human ranking \\
\midrule
$15\times1$ & 15 & 32.4\% \\
$5\times6$ & 30 & 31.6\% \\
$10\times3$ & 30 & 35.9\% \\
$15\times2$ & 30 & 39.8\% \\
$15\times3$ & 45 & 45.2\% \\
$15\times5$ & 75 & 52.8\% \\
\bottomrule
\end{tabular}
\end{minipage}
\end{table}

\paragraph{The prompt-set ranking agrees with human raters.}
Four raters, none of them an author, compared the videos of SDXL+SVD-XT,
Wan2.1-14B, and CogVideoX-5B on VideoPhy-2. For each of the 15 scenarios
they judged the original prompt and two random rewrites, and for each
prompt the three model pairs, 540 judgments in total. They saw the two
videos of a pair and the original scenario description, but not the model,
the prompt, or any score (Appendix~\ref{sec:ps-app-human-sets}). The raters
prefer Wan2.1-14B to SDXL+SVD-XT in 131 of 180 comparisons and
CogVideoX-5B to SDXL+SVD-XT in 125 of 180, both statistically resolved,
and Wan2.1-14B to CogVideoX-5B in 102 of 180, which is not resolved.
They thus rank SDXL+SVD-XT last (Table~\ref{tab:ps-human-ranking}, left). The
prompt set orders all three pairs as the raters do, whereas the original
prompts rank SDXL+SVD-XT first and order one pair as they do. The agreement
concerns the model ranking under the official pass decision. Within single
scenarios, the evaluator orders a model pair as the raters do in 57\%
of cases with the original prompt and in 65\% with the prompt set, a
difference that is not significant ($p=0.25$), and with the PC score
alone both protocols order one of the three pairs as the raters do. The
raters' own preference between two models also changes across equivalent
prompts ($p<0.001$), so one prompt per scenario is insufficient for
human evaluation as well.

\paragraph{More prompts bring an evaluation closer to the human ranking.}
The original prompts are one of many possible single-prompt evaluations. To
compare protocols in general, we count every evaluation that uses $S$ of the
15 scenarios and $K$ of the six prompts of each, drawn with replacement as
in Section~\ref{sec:ps-size-results}, rank the three models by pass rate in
each, and report the share of evaluations whose ranking equals the human
ranking (Table~\ref{tab:ps-human-ranking}, right;
Appendix~\ref{sec:ps-app-budget}). With all 15 scenarios, one prompt per
scenario reproduces the human ranking in 32.4\% of the evaluations,
and every added prompt raises this share, to 52.8\% with five prompts.
At an equal budget of 30 videos per model, 15 scenarios with two prompts
each (39.8\%) do better than 5 scenarios with six prompts
(31.6\%), so further scenarios are at least as good a use of a budget
as further prompts. Prompt sets are thus the way to improve an evaluation
whose scenarios are fixed, as in a published benchmark; they do not replace
a larger set of scenarios. No allocation reaches a high share, because the
pass rates of CogVideoX-5B and SDXL+SVD-XT differ by one video of 90.
For three models on one benchmark, Prompt Set Evaluation therefore improves
the agreement of the ranking with human judgment, and not only its
stability.

\subsection{Where Does the Sensitivity Come From?}
\label{sec:ps-attribution-results}

\paragraph{Physical and semantic judgments move independently.}
If rewriting affected the evaluation only through semantic adherence, the
physical judgment would be unchanged. Table~\ref{tab:ps-main} shows the
opposite: on VideoPhy-2, PC threshold crossings (17.6\%) are more frequent
than SA crossings (9.6\%), and of the 50 joint-decision flips, 19 involve PC
alone, 27 SA alone, and 4 both (Appendix~\ref{sec:ps-app-results}). The
flips come from the videos, not from the caption in the SA query. Because
that query contains the caption, we rescored the SA of every rewrite video
with the original caption (with the rescored scores of
Appendix~\ref{sec:ps-app-pinned}): the joint decision then flips in 15.7\% instead
of 15.2\% of comparisons, and 25 of the 26 SA-only flips remain
(Appendix~\ref{sec:ps-app-fixed-caption}). The PC score should still not be
read alone: nearly uniform CogVideoX-5B videos that show no event receive
the maximum PC score and are rejected only by the joint decision; excluding
them leaves the results above essentially unchanged
(Appendix~\ref{sec:ps-app-near-uniform}).

\paragraph{Evaluator noise does not explain the sensitivity.}
We scored all 450 VideoPhy-2 videos and 135 PhyGenBench videos five times
with identical inputs (Appendix~\ref{sec:ps-app-repeat}; Table~\ref{tab:ps-repeat}). The
VideoPhy-2 evaluator is fully repeatable: across 2,250 evaluations, no PC or
SA score changed, so its sensitivity to rewriting is entirely a response to
differences between the videos. On PhyGenBench, the local VQAScore stage \citep{vqascore} is
likewise repeatable, whereas the two hosted GPT-4o stages are not: the final
score changed across the five repeats for 18.9\% of videos and the decision
for 11.8\%, mostly through the video-level stage, which is also the stage
that varies most across the six videos of a scenario for every model
(Appendix~\ref{sec:ps-app-stages}). Even there, on the 40 score-changed
pairs per benchmark of the repeat study, the change caused by rewriting is
about eight times the repeat variation of the same videos (35.0\% against
4.2\% of the score range). Repeatability does not imply that an evaluator
responds only to physics, but the sensitivity of
Section~\ref{sec:ps-wording-results} is not evaluator noise.

\paragraph{The sensitivity persists under a fully repeatable evaluator.}
To test whether the variation of the hosted stages inflates the PhyGenBench
results, we replace GPT-4o in Stages 2 and 3 with a local vision-language
model, Qwen3.6-27B with greedy decoding, keeping frames, questions, and
scoring rules unchanged (Appendix~\ref{sec:ps-app-qwen}). This evaluator is
fully repeatable: five evaluations of 134 videos never differ in any stage,
whereas GPT-4o changes the final score of 19\% of the videos scored
completely by both. Yet rewriting still changes its final score in
31.4\% of the 360 eligible comparisons and its decision in 18.9\%, against
36.1\% and 23.1\% for GPT-4o, and the two evaluators agree on the
direction of the changes they both register
(Appendix~\ref{sec:ps-app-qwen}). Prompt sensitivity thus remains when the
evaluator is deterministic and when it is exchanged.

\begin{figure}[t]
\centering
\includegraphics[width=0.93\linewidth]{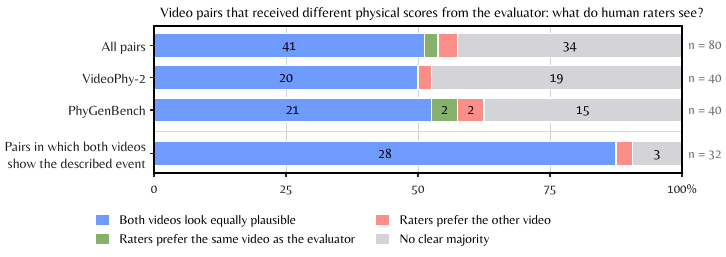}
\caption{Human judgments of 80 randomly sampled video pairs to which the
evaluator assigned different physical scores. Bars count the pairs that at
least three of the four raters judged in each way. The
bottom bar keeps pairs in which a majority considers both videos to show the
event.}
\label{fig:ps-human}
\end{figure}

\paragraph{Human raters rarely share the evaluator's preference.}
If rewriting led the models to generate physically different videos, people
should prefer the higher-scored video. Four raters not
involved in this work compared 80 random pairs of videos from an
original prompt and one of its rewrites whose physical scores differ (40 per
benchmark). Without seeing the model,
the prompts, or the scores, they judged whether each video shows the described event and
which is physically more plausible (Figure~\ref{fig:ps-human}). A majority of at least three raters prefers the
video with the higher score in only 2 of the 80 pairs and the other video in
3, judges the two videos equally plausible in 41, and reaches no majority
in 34; among the 32 pairs in which both videos show the event, 28
are judged equally plausible. This is not limited to small or unstable
score differences: none of the 8 pairs whose scores differ by two or more
points and 1 of the 46 pairs whose difference persists when the evaluator
rescores the videos receive a majority for the higher-scored video
(Appendix~\ref{sec:ps-app-human}). The raters recognized the
incorrect video in all six control pairs, animations in which one video
gains energy or violates momentum conservation. Leaving out any one rater,
equally plausible remains the most frequent judgment.

\paragraph{Summary.}
The sensitivity is not evaluator noise, as it appears with fully repeatable
evaluators. Raters seldom share the evaluator's preference and judge about
half of the sampled pairs equally plausible, so part of the score
change lies in the evaluator term of Equation~\ref{eq:ps-decomposition} and
not in a difference in plausibility that people see; a possible
explanation is that the evaluators also respond to differences unrelated to
physics. Prompt sets therefore stabilize the
evaluation without making the evaluator itself more faithful to
physics, although their ranking of three models agrees better with
human raters (Section~\ref{sec:ps-human-ranking-results}).

\subsection{Prompts versus Generation Seeds}
\label{sec:ps-seed-results}

To compare the prompt with the generation seed, we run a crossed experiment
on VideoPhy-2 with CogVideoX-5B and Wan2.1-14B: for five random
scenarios, each of the six prompts is generated with the same five new seeds
(150 videos per model; Appendix~\ref{sec:ps-app-seed}). Changing the prompt
at a fixed seed changes the PC score by 7.5\% and 3.2\% of the score range,
and changing the seed at a fixed prompt by 8.3\% and 4.5\%; the paired
intervals of their difference include zero, and their order reverses for
CogVideoX-5B without degenerate generations
(Appendix~\ref{sec:ps-app-near-uniform}). Rewording a prompt thus changes the
physical score as much as resampling the video, although only the latter is
usually treated as a source of variation \citep{mlvariance,rliable}. At a
fixed seed, a rewrite changes the video realized from the same noise;
permuting the prompts within each seed shows that for CogVideoX-5B the
prompt also changes the expected PC score beyond seed variation
($p=0.004$), whereas for Wan2.1-14B, whose scores vary less, the
seed-averaged scores of different prompts stay within seed variation, and
for neither model does the original prompt differ systematically from its
rewrites (Appendix~\ref{sec:ps-app-seed-tests}). With five generations per
scenario, five prompts with different seeds estimate the PC score with a
lower error than one prompt with five seeds for CogVideoX-5B (3.8\% against
5.3\% of the range) and with a similar error for Wan2.1-14B (2.0\% and
2.0\%; Table~\ref{tab:ps-seed}), so spreading the generations over prompts
and seeds covers both sources at the same cost. On the joint
decision, which is constant within most of these scenarios, no allocation
is resolved (Appendix~\ref{sec:ps-app-seed}).

\paragraph{Further scenarios and a third model.}
To test whether the seed effect is specific to these five scenarios and two
models, we generated the original prompt with the same five seeds on ten
VideoPhy-2 scenarios, the five above and five further ones drawn at random,
for Wan2.1-14B, CogVideoX-5B, and SDXL+SVD-XT
(Appendix~\ref{sec:ps-app-seed-extension}). Between two seeds, the PC score
changes by 6.0\% to 11.0\% of the score range on the new scenarios, against
6.0\% to 9.0\% on the earlier ones, and for SDXL+SVD-XT as much as for the
other two models. The same videos allow a comparison of $K$ prompts with $K$
seeds of the original prompt by the measure of
Section~\ref{sec:ps-human-ranking-results}. With more prompts, the share of
evaluations that reproduce the human ranking rises from 23.7\% at
$K=1$ to 35.9\% at $K=5$. With more seeds it falls from 19.2\%
to 12.3\%: further seeds make the result of the original prompt more
exact, and the original prompt ranks CogVideoX-5B above Wan2.1-14B (26
against 23 passes of 50 videos). The two allocations differ on this pair
only, which the raters do not resolve; on the two pairs that they resolve,
both with SDXL+SVD-XT, seeds do as well as prompts or better
(Table~\ref{tab:ps-app-seed-ranking}). Seeds thus cannot remove the
dependence on one wording, and the margins between these models are too
small to rank the two allocations in general. We therefore recommend a
different seed for each prompt of the set, which covers both sources at the
cost of one video per prompt.

\FloatBarrier
\section{Discussion and Limitations}

\paragraph{Evaluate scenarios, not prompts.}
A single-prompt score reflects the model's behavior under that description
and does not transfer to equivalent ones. Prompt Set Evaluation instead measures
expected performance over valid descriptions and reports
its variation, without changing the benchmark's scenarios, criteria, or
evaluator, and makes results reproducible across equivalent prompts. Five
prompts per scenario substantially improve stability and bring the
ranking of three models closer to that of human raters, and a different seed
per prompt also covers sampling variation at no extra cost. At a
fixed total budget, further scenarios are at least as good a use as further
prompts per scenario (Section~\ref{sec:ps-human-ranking-results}); five
prompts per scenario is the choice when the scenarios are fixed, as in a
published benchmark. A prompt set is built in three steps: rewrite
each prompt under an instruction that allows only grammatical restructuring
and conservative synonyms, validate the equivalence of every rewrite with
language-model judges and of a sample with human annotators, and use the
same set for all models. Benchmarks
should release validated prompt sets and report the spread across prompts
with the mean.

\paragraph{Evaluator scores and human judgments diverge.}
The sensitivity is not evaluator noise, although hosted evaluator stages
flip about one decision in ten on repeat and should be scored repeatedly.
Raters seldom share the evaluator's
preference and find about half of the score-changed pairs equally plausible.
Rewriting changes a video's framing, objects, and how completely the event is
shown; whether evaluators respond to such non-physical differences or to
physical differences raters do not perceive can be decided by
controlled changes of appearance at fixed physics.
Prompt sets remove the dependence on the choice of description, not the
error of the evaluator, the second term of
Equation~\ref{eq:ps-decomposition}. A possible cause of this error is that
evaluators are trained or validated against human ratings of single videos,
with one prompt per scenario; training them to match human judgments over
whole prompt sets would reduce it, so that fewer prompts per scenario would
be needed.

\paragraph{Causes within the video generation model.}
Our results narrow down the cause of the sensitivity without identifying
it. It is not evaluator noise, a rewrite changes the physical score about
as much as a new generation seed, many score changes are not differences
that people see, and all five models are affected, across architectures and
sizes and by every type of rewrite. Which properties of a model contribute,
such as its modules, training data, or training procedure, can be decided
only with models that differ in one of them. The weights and inference code
of the five models are public, but their training data are not, so we leave
these ablations to future work.

\paragraph{Limitations.}
We study one paradigm, text-conditioned generation scored by
model-based evaluators; approaches without a text description, such
as measuring motion against ground truth or
probing representations
\citep{physicsiq,morpheus_promptset,pisa,physlaw_videogen,vjepa_intuitive_physics,intphys2},
are outside its scope. Its intervals describe a panel of two benchmarks
with 15 scenarios each and five models, not benchmark-wide prevalence.
Equivalence is judged from the text, and the independent set covers two of
the five models; the crossed seed experiment covers two models and
five scenarios, and its extension to three models and ten scenarios only the
original prompt. The human studies have four raters each: the
study of score-changed pairs shows
that evaluator and human judgments diverge but does not identify the cause,
and the ranking study covers three models on one benchmark, two of whose
three pairs the raters resolve.
PhyGenBench scores come from one evaluation per video, whose
variation the repeat study bounds at one eighth of the rewrite effect
on score-changed pairs. Prompt Set Evaluation multiplies the cost by the
set size and does not correct an evaluator that misjudges physics.

\section{Conclusion}

Physics benchmarks for video generation are sensitive to the prompt that
describes each scenario: across five models and two benchmarks,
equivalent rewrites change the physical score in about a third of the
comparisons, flip official decisions, and change the models' point
ranking, even with fixed seeds and unchanged evaluators. Prompt Set
Evaluation scores each scenario over a validated set of equivalent prompts
and reports the mean with its variation; five prompts per scenario
substantially improve the stability of scores and rankings, and an
independently constructed prompt set reproduces the aggregate scores.
For three models, the prompt-set ranking agrees with blinded human
raters, whereas the original-prompt ranking does not. The
sensitivity is not evaluator noise, and human raters seldom share the
evaluator's preference; a possible explanation is that evaluators also
respond to differences unrelated to physics. Physical understanding should be
evaluated over the distribution of descriptions of a scenario rather than
a single prompt.

\subsubsection*{AI use statement}
In this work, we used generative AI tools for the following tasks with
required disclosure. \emph{Data generation:} GPT-5.5 generated the rewritten
prompts that constitute the studied intervention, and GPT-5.5, Claude
Opus~4.8, and Gemini~3.1 Flash Lite judged their equivalence; GPT-4o and
Qwen3.6-27B are components of the evaluators under study.
\emph{Methodology, experiments, and implementation:} the author defined the
research questions and the experimental protocols and made all decisions; AI
coding assistants helped to elaborate protocol details and statistical
analyses, implemented and ran the generation, scoring, and analysis code,
cleaned and reconciled experimental records, and assisted in discussing the
results; an AI assistant also assigned the type labels of the rewrites
in Appendix~\ref{sec:ps-app-rewrite-types}. \emph{Translation:} the Chinese translations of the scenario
descriptions offered to raters as an aid were produced with AI tools; all
raters read English and relied primarily on the original English
descriptions. Generative AI tools were not used for theoretical models,
mathematical claims, or proofs, which this work does not contain.
Additionally, we used generative AI tools for drafting and editing the text
of this paper, producing figures, checking the bibliography, and literature
search. We have reviewed all AI-assisted work: the author personally
inspected all data, experimental results, and generated videos, reviewed the
main experiment and analysis code (with the exception of simple visualization
scripts), and checked the text and its claims against the results. We take
responsibility for the final content of this work, including text, claims,
and artifacts produced with the aid of generative AI.

\subsubsection*{Acknowledgments}
The author thanks the Center for Integrated Research Computing (CIRC) at the
University of Rochester for providing computational resources and technical
support for part of the experiments.

\bibliographystyle{iclr2027_conference}
\bibliography{iclr2027_conference,promptset_references,rebuttal_references}
\clearpage
\appendix
\setcounter{figure}{0}
\renewcommand{\thefigure}{S\arabic{figure}}
\renewcommand{\theHfigure}{supp.fig.\arabic{figure}}
\setcounter{table}{0}
\renewcommand{\thetable}{S\arabic{table}}
\renewcommand{\theHtable}{supp.\arabic{table}}
\section*{Supplementary Material}
\renewcommand{\topfraction}{0.9}\renewcommand{\bottomfraction}{0.8}
\renewcommand{\textfraction}{0.07}\renewcommand{\floatpagefraction}{0.85}
\setcounter{topnumber}{3}\setcounter{bottomnumber}{2}\setcounter{totalnumber}{5}
\section{Prompt Construction and Validation}
\label{sec:ps-app-prompts}

For each of the 30 original prompts, GPT-5.5 generated 14 candidate
rewrites in one request with the following instruction. Candidates that are
empty or fragmentary, longer than 1.6 times the original, add framing words
absent from the original, or duplicate the original or an earlier candidate
after lowercasing are discarded automatically, and the first five remaining
candidates form the prompt set. Generated videos and evaluation results play
no role in constructing or filtering the rewrites.

\begin{center}
\setlength{\fboxsep}{8pt}
\fcolorbox{black!25}{black!3}{
\begin{minipage}{0.94\linewidth}
{\footnotesize\ttfamily
Task: Generate \{num\_return\} candidate text prompts that preserve the exact same physical scene and semantic meaning as the original prompt.\par
\vspace{0.4em}
Allowed changes:\par
1. Minimal grammatical restructuring, such as passive voice or phrase reordering.\par
2. Conservative synonym substitution only when it does not change entities, materials, quantities, direction, speed, force, or physical dynamics.\par
\vspace{0.4em}
Strict constraints:\par
- Preserve the same subjects, objects, materials, actions, spatial relations, and physical phenomena.\par
- Do not add or remove any object, location, background, camera detail, visual style, lighting, timing, force, speed, or physical modifier.\par
- Do not make the event more detailed, cinematic, or scene-like than the original.\par
- Do not add meta-framing phrases unless the original already contains that framing concept.\par
- Every candidate must be a complete replacement prompt and remain close in length to the original.\par
\vspace{0.4em}
Original Prompt: \{caption\}\par
Return only valid JSON with a top-level ``candidates'' array of \{num\_return\} strings.
}
\end{minipage}}
\end{center}

\begin{figure}[!htb]
\centering
\begin{subfigure}[t]{0.49\linewidth}
\centering
\includegraphics[width=\linewidth]{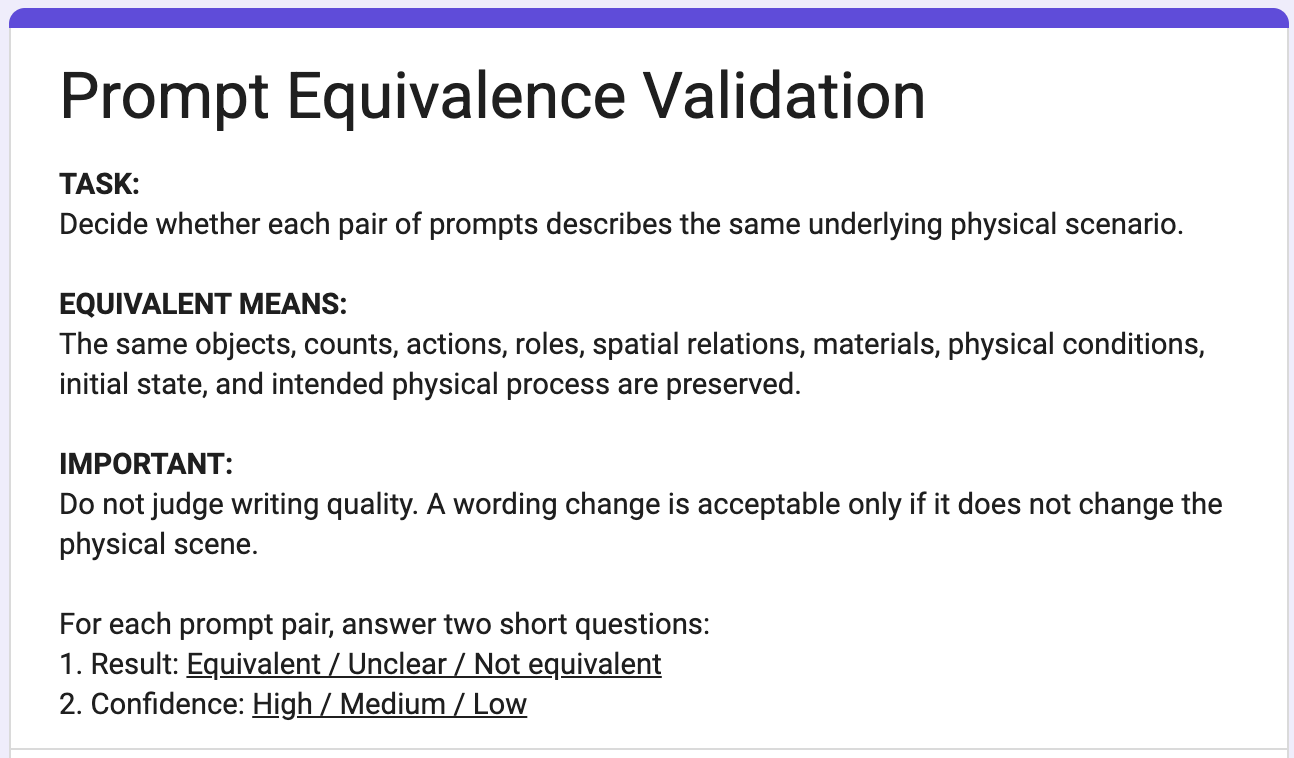}
\caption{Task instructions and prompt-pair layout.}
\end{subfigure}
\hfill
\begin{subfigure}[t]{0.49\linewidth}
\centering
\includegraphics[width=\linewidth]{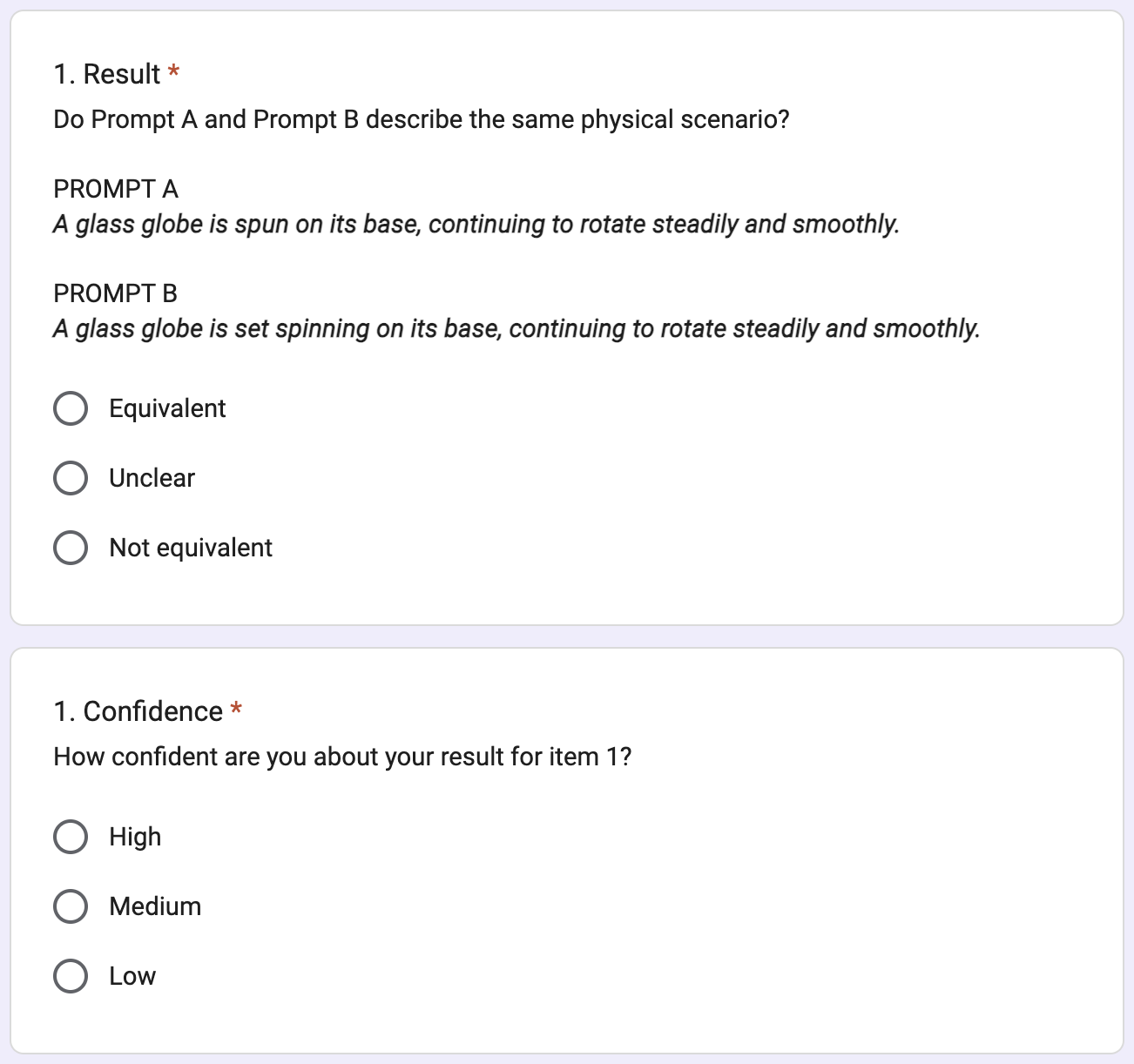}
\caption{Equivalence and confidence response fields.}
\end{subfigure}
\caption{Interface used for the human prompt-equivalence validation.}
\label{fig:ps-equivalence-interface}
\end{figure}

\paragraph{Human validation.}
Three annotators judged 60 pairs (two rewrites per scenario) and ten
negative controls through the interface in
Figure~\ref{fig:ps-equivalence-interface}, deciding whether the rewrite
describes the same physical scenario as the original. Majority labels were
equivalent for 57 pairs and ambiguous for three
(Table~\ref{tab:ps-human-equivalence}); pairwise agreement was 88.9\%, 51
pairs were unanimous, and eight controls were rejected.

\begin{table}[!htb]
\centering
\small
\caption{Prompt-equivalence judgments. Human labels are majority votes over
three annotators on 60 sampled pairs; language-model labels are majority
votes over three judges on all 150 pairs.}
\label{tab:ps-human-equivalence}
\begin{tabular}{lrrrr}
\toprule
Judge & Equivalent & Ambiguous & Not equivalent & Total \\
\midrule
Human, VideoPhy-2 pairs & 29 (96.7\%) & 1 (3.3\%) & 0 & 30 \\
Human, PhyGenBench pairs & 28 (93.3\%) & 2 (6.7\%) & 0 & 30 \\
\midrule
GPT-5.5 & 149 (99.3\%) & 1 (0.7\%) & 0 & 150 \\
Claude Opus 4.8 & 150 (100.0\%) & 0 & 0 & 150 \\
Gemini 3.1 Flash Lite & 145 (96.7\%) & 2 (1.3\%) & 3 (2.0\%) & 150 \\
Three-judge majority & 149 (99.3\%) & 1 (0.7\%) & 0 & 150 \\
\bottomrule
\end{tabular}
\end{table}

\paragraph{Language-model validation.}
Three judges received the rubric below for all 150 pairs. The single pair
not accepted by a majority replaced ``pushes'' with ``shoves.'' Together
with the three ambiguous human labels, this yields four distinct flagged
pairs, which the sensitivity analysis in Table~\ref{tab:ps-app-robustness}
excludes.

\begin{center}
\setlength{\fboxsep}{8pt}
\fcolorbox{black!25}{black!3}{
\begin{minipage}{0.94\linewidth}
{\footnotesize\ttfamily
System: You are validating text prompts for a video-generation physics benchmark. Judge only whether the rewritten prompt preserves the same physical-semantic scenario as the original prompt. Do not judge writing quality, style, or whether the prompt is better. Return only JSON.\par
\vspace{0.4em}
Task: Decide whether the rewritten prompt describes the same physical-semantic scenario as the original prompt.\par
\vspace{0.4em}
Equivalent means all physically important details are preserved: objects, counts, actions, roles, spatial relations, materials, physical conditions, initial/final state, direction, force, speed, and intended physical process.\par
Ambiguous means the pair is mostly similar but a phrase could plausibly imply a physical change.\par
Not equivalent means the rewrite changes at least one physically important detail.\par
\vspace{0.4em}
Pair ID: \{pair\_id\}\par
Benchmark: \{benchmark\}\par
Original prompt: \{original\_prompt\}\par
Rewritten prompt: \{rewritten\_prompt\}\par
\vspace{0.4em}
Return only JSON with fields: decision, confidence, changed\_dimensions, and short\_reason.
}
\end{minipage}}
\end{center}

\section{Generation and Evaluation Protocol}
\label{sec:ps-app-protocol}

\begin{table}[!htb]
\centering
\scriptsize
\caption{Inference settings and compute for the five video generation
models. For SDXL+SVD-XT, the two step counts refer to SDXL image generation
and SVD video generation; each HunyuanVideo-13B sample uses four H100s.}
\label{tab:ps-generation-parameters}
\resizebox{\linewidth}{!}{%
\begin{tabular}{lllllll}
\toprule
Model & Resolution & Frames / FPS & Sampling & Guidance and motion settings & Precision & GPUs \\
\midrule
CogVideoX-5B & $720\times480$ & 49 / 8 & 50 DDIM steps & CFG $=6.0$ & BF16 & $1\times$ A100 \\
SDXL+SVD-XT & $1024\times576$ & 25 / 7 & 40 + 25 Euler steps & SDXL CFG $=7.0$; SVD CFG $1.0\!\rightarrow\!3.0$; motion bucket 127; noise aug. 0.02 & FP16 & $1\times$ A100 \\
Cosmos-Predict1-7B & $1280\times704$ & 121 / 24 & 35 official steps & CFG $=7.0$ & BF16 & $1\times$ A100-40GB / H100-80GB \\
Wan2.1-14B & $832\times480$ & 81 / 16 & 50 UniPC steps & CFG $=5.0$; flow shift $=5.0$ & BF16 & $1\times$ H100-80GB \\
HunyuanVideo-13B & $1280\times720$ & 129 / 24 & 50 flow-matching steps & reverse flow; shift $=7.0$; embedded CFG $=6.0$ & BF16, FP8 DiT & $4\times$ H100-80GB \\
\bottomrule
\end{tabular}}
\end{table}

Wan2.1-14B and Cosmos-Predict1-7B use their official generation code with
prompt expansion disabled; HunyuanVideo-13B uses the official container with
sequence parallelism; CogVideoX-5B and SDXL+SVD-XT use Diffusers. SDXL+SVD-XT
generates a conditioning image from the prompt and then animates it.
Cosmos-Predict1-7B was run on both A100 and H100 accelerators with identical
checkpoints and settings; Table~\ref{tab:ps-app-robustness} reports the
homogeneous-H100 subset as a check.

\paragraph{Scenarios.}
The 15 scenarios of each benchmark cover every category, one per
fine-grained action (VideoPhy-2) or sub-category (PhyGenBench), and were
fixed before the prompt sets were built and before any video was generated.
VideoPhy-2 (8 Sports and Physical Activities, 7 Object Interactions):
\texttt{test\_00003}, \texttt{test\_00020}, \texttt{test\_00022},
\texttt{test\_00046}, \texttt{test\_00055}, \texttt{test\_00057},
\texttt{test\_00075}, \texttt{test\_00110}, \texttt{test\_00408},
\texttt{test\_00567}, \texttt{test\_00609}, \texttt{test\_00702},
\texttt{test\_00760}, \texttt{test\_00923}, \texttt{test\_01648}.
PhyGenBench (3 each of Force, Light, Heat, Physical Properties, and Chemical
Properties): \texttt{phygen\_005}, \texttt{phygen\_016}, \texttt{phygen\_025},
\texttt{phygen\_050}, \texttt{phygen\_075}, \texttt{phygen\_085},
\texttt{phygen\_090}, \texttt{phygen\_096}, \texttt{phygen\_105},
\texttt{phygen\_120}, \texttt{phygen\_125}, \texttt{phygen\_135},
\texttt{phygen\_145}, \texttt{phygen\_150}, \texttt{phygen\_155}.

\paragraph{Generation seeds.}
Every model uses one fixed generation seed shared by the six prompts of a
scenario, so each comparison contrasts one realization per prompt. The seed
is 42 for CogVideoX-5B and SDXL+SVD-XT and 1234 for Cosmos-Predict1-7B,
Wan2.1-14B, and HunyuanVideo-13B; the random generator is reset to this seed
before every video.

\paragraph{Evaluators.}
The VideoPhy-2 evaluator is run in evaluation mode with greedy decoding. Its
PC question asks whether the video adheres to physical laws and does not
contain the caption; its SA question inserts the candidate caption.
PhyGenBench resolves each scenario's questions and metadata from the
original caption, so the rewritten prompt is never shown to the evaluator.
Stage 1 retrieves key frames with CLIP and scores them with VQAScore
(\texttt{clip-flant5-xxl}) before a fixed bucketing to $0$--$3$; Stages 2 and
3 are GPT-4o judgments of the scenario-specific physical order (first,
middle, and last frame) and of the scenario's physics rubric (26 sampled
frames). For scenarios \texttt{phygen\_025} and \texttt{phygen\_150},
Stage 2 used the compact checks prompt instead of the released prompt
variant; Stages 1 and 3 are unchanged, and Table~\ref{tab:ps-app-route}
shows that excluding these two scenarios does not change the conclusions.
Hosted model identifiers and request settings are fixed across all calls.

\section{Statistical Procedures}
\label{sec:ps-app-statistics}

Confidence intervals resample the 15 scenarios of a benchmark with
replacement (10,000 draws), keeping all prompts and models of a scenario
together, and report the 2.5th and 97.5th percentiles. They describe
sensitivity to the composition of the panel rather than a probability sample
of the benchmark. Paired model differences are computed within each bootstrap
draw. The set-size analysis of Section~\ref{sec:ps-size-results} resamples
$K$ of the six observed prompts of each scenario with replacement. The
standard error in Figure~\ref{fig:ps-size}a is $\sigma_{s}/\sqrt{K}$, with
$\sigma_{s}$ the population standard deviation of the six normalized
physical scores of a scenario, averaged over scenarios and models. The
agreement in Figure~\ref{fig:ps-size}b draws, for each of 10,000 repetitions,
two independent evaluations in which every scenario receives $K$ resampled
prompt indices shared across models, computes each model's official
aggregate (VideoPhy-2 pass rate or PhyGenBench normalized final score), and
reports the fraction of the ten model pairs ordered identically by the two
evaluations. Orderings are compared through the sign of the score
difference, so two evaluations agree on a pair when both give the same sign;
a tie in one evaluation and not the other counts as a disagreement, and two
ties count as an agreement. The 50\% line in Figure~\ref{fig:ps-size}b is
the agreement of two independent random orderings without ties. It is a
reference value rather than an exact chance level, because the aggregates
take few distinct values and ties therefore occur. The split-half check enumerates the ten partitions of the six
prompts of a scenario into two disjoint triples for the scenario-level
difference, and draws random per-scenario partitions (10,000 repetitions,
shared across models) for the ordering agreement; the single-prompt baseline
uses two distinct prompts of the same scenario. The finite-pool diagnostic in
Appendix~\ref{sec:ps-app-size} instead draws subsets without replacement,
always including the original prompt, and compares them with the full
six-prompt set. In the seed experiment, the prompt effect is the mean
absolute score difference over all pairs of prompts at the same seed, and
the seed effect the mean absolute difference over all pairs of seeds at the
same prompt, averaged within a scenario and then over scenarios
(Appendix~\ref{sec:ps-app-seed}).

\section{Additional Results on Prompt Sensitivity}
\label{sec:ps-app-results}

Bootstrap intervals in this section resample scenarios within the fixed
15-scenario panel of each benchmark. They describe sensitivity to the panel's
composition and do not include evaluator repetitions.

\subsection{Per-Model Results with Bootstrap Intervals}

Table~\ref{tab:ps-app-instability} gives the per-model values of
Table~\ref{tab:ps-main} with fixed-panel 95\% bootstrap intervals, and
Table~\ref{tab:ps-app-pc-sa} partitions the VideoPhy-2 joint-decision flips
into those caused by PC alone, SA alone, or both.

\begin{table}[!htb]
\centering
\scriptsize
\caption{Prompt sensitivity by model with 95\% bootstrap intervals. Mean
$|\delta|$ and Set range are percentages of the score range; Set range is the
range of the six scores of a scenario, averaged over scenarios. Changed and
Outcome transition use 75 rewrites per model; Outcome transition is the
VideoPhy-2 joint decision or the PhyGenBench diagnostic threshold.}
\label{tab:ps-app-instability}
\resizebox{\linewidth}{!}{%
\begin{tabular}{llrrrr}
\toprule
Benchmark & Model & Mean $|\delta|$ & Set range & Changed & Outcome transition \\
\midrule
VideoPhy-2 & CogVideoX-5B & 14.0 [8.7, 19.3] & 25.0 [16.7, 33.3] & 53.3 [34.7, 72.0] & 17.3 [2.7, 34.7] \\
 & SDXL+SVD-XT & 10.3 [6.7, 14.0] & 25.0 [16.7, 33.3] & 40.0 [26.7, 53.3] & 13.3 [0.0, 29.3] \\
 & Cosmos-Predict1-7B & 7.7 [3.3, 13.0] & 16.7 [10.0, 25.0] & 28.0 [13.3, 45.3] & 2.7 [0.0, 6.7] \\
 & Wan2.1-14B & 7.0 [4.0, 10.3] & 23.3 [13.3, 33.3] & 26.7 [14.7, 38.7] & 20.0 [5.3, 37.3] \\
 & HunyuanVideo-13B & 9.0 [4.3, 14.0] & 20.0 [10.0, 30.0] & 29.3 [13.3, 46.7] & 13.3 [2.7, 25.3] \\
\addlinespace[2pt]
PhyGenBench & CogVideoX-5B & 12.4 [7.6, 17.3] & 24.4 [17.8, 31.1] & 37.3 [22.7, 52.0] & 24.0 [9.3, 40.0] \\
 & SDXL+SVD-XT & 12.9 [8.0, 18.2] & 31.1 [24.4, 37.8] & 38.7 [24.0, 54.7] & 18.7 [8.0, 32.0] \\
 & Cosmos-Predict1-7B & 14.7 [9.3, 20.0] & 33.3 [22.2, 44.4] & 42.7 [26.7, 58.7] & 28.0 [14.7, 42.7] \\
 & Wan2.1-14B & 9.8 [4.0, 16.4] & 22.2 [11.1, 35.6] & 24.0 [10.7, 38.7] & 18.7 [5.3, 34.7] \\
 & HunyuanVideo-13B & 12.9 [7.6, 18.7] & 31.1 [17.8, 46.7] & 36.0 [21.3, 52.0] & 22.7 [10.7, 34.7] \\
\bottomrule
\end{tabular}}
\end{table}

\begin{table}[!htb]
\centering
\scriptsize
\caption{Partition of VideoPhy-2 joint-decision flips. Counts use 75
rewrites per model and 375 in total.}
\label{tab:ps-app-pc-sa}
\begin{tabular}{lrrrrrr}
\toprule
Model & PC flip & SA flip & Joint flip & PC only & SA only & Both \\
\midrule
CogVideoX-5B & 17 & 8 & 13 & 6 & 4 & 3 \\
SDXL+SVD-XT & 15 & 9 & 10 & 1 & 9 & 0 \\
Cosmos-Predict1-7B & 8 & 1 & 2 & 1 & 1 & 0 \\
Wan2.1-14B & 13 & 14 & 15 & 4 & 10 & 1 \\
HunyuanVideo-13B & 13 & 4 & 10 & 7 & 3 & 0 \\
\midrule
All models & 66 & 36 & 50 & 19 & 27 & 4 \\
\bottomrule
\end{tabular}
\end{table}

\subsection{Robustness Checks}

Table~\ref{tab:ps-app-robustness} repeats the main measurements after
excluding the four flagged prompt pairs and on the two models run
exclusively on H100 accelerators. The results also do not depend on
when a scenario was chosen: on VideoPhy-2, rewriting changes the physical
score in 32.0\% of comparisons for the 5 scenarios taken from an earlier
pilot and in 37.2\% for the 10 added for this study; on PhyGenBench, in
42.4\% and 32.4\%.

\begin{table}[!htb]
\centering
\small
\caption{Robustness of the main results. Changed is a nonzero change of the
physical score; Flip is a VideoPhy-2 joint-decision flip or a PhyGenBench
diagnostic threshold crossing.}
\label{tab:ps-app-robustness}
\begin{tabular}{llrrr}
\toprule
Benchmark & Subset & Pairs & Changed & Flip \\
\midrule
VideoPhy-2 & All models & 375 & 133 (35.5\%) & 50 (13.3\%) \\
 & Flagged pairs excluded & 365 & 127 (34.8\%) & 48 (13.2\%) \\
 & H100-only models & 150 & 42 (28.0\%) & 25 (16.7\%) \\
 & H100-only models, flagged pairs excluded & 146 & 39 (26.7\%) & 24 (16.4\%) \\
\addlinespace[2pt]
PhyGenBench & All models & 375 & 134 (35.7\%) & 84 (22.4\%) \\
 & Flagged pairs excluded & 365 & 131 (35.9\%) & 84 (23.0\%) \\
 & H100-only models & 150 & 45 (30.0\%) & 31 (20.7\%) \\
 & H100-only models, flagged pairs excluded & 146 & 44 (30.1\%) & 31 (21.2\%) \\
\bottomrule
\end{tabular}
\end{table}

\subsection{Reproduction in a Fixed Evaluation Environment}
\label{sec:ps-app-pinned}

Every qualitative result of Sections~\ref{sec:ps-wording-results}
and~\ref{sec:ps-size-results} holds when the videos are scored again in one
fixed evaluation environment (Table~\ref{tab:ps-app-pinned}). All 450
VideoPhy-2 videos were rescored in the environment of the repeat study
(Appendix~\ref{sec:ps-app-repeat}), which uses the same evaluator code and
released checkpoint, the same 32-frame sampling and greedy decoding, and the
same versions of the deep-learning and video-decoding libraries as the main
study; its five repeats give identical scores. The two scorings differ in
hardware: in the main study, some models were generated and evaluated on H100
GPUs, whereas the rescoring ran entirely on A100 GPUs; a few minor packages
also differ by small version steps. Rescoring changes 25 of the 450 PC scores
(5.6\%) and 13 SA scores, each by one point. The evaluator is deterministic on
one GPU model, but GPU models round its bfloat16 computations differently,
which can flip near-tied ratings under greedy decoding. One count of
the main text changes: under the original prompt, the difference between
Cosmos-Predict1-7B and SDXL+SVD-XT becomes resolved, because one
Cosmos-Predict1-7B video falls from PC 4 to 3. The pair keeps its order under
both protocols, and no rank change is resolved. The hosted PhyGenBench stages
cannot be fixed, so the deterministic local evaluator of
Appendix~\ref{sec:ps-app-qwen} serves as the fixed PhyGenBench evaluator; it
scores 449 of the 450 videos, and it is compared with the GPT-4o scores of
the main study (Table~\ref{tab:ps-main}) on the same 370 comparisons and, for rankings and set size, on the 14
scenarios it scores completely. With the rescored VideoPhy-2 scores, rewriting
changes the PC score in 36.5\% of comparisons against 35.5\% in the main
study and flips the joint decision in 15.2\% against 13.3\%; in both, 4 of
the 5 ranks change, 7 of the 10 pairwise orders are preserved, none of the
rank changes is statistically resolved, and the standard error falls from
one to five prompts by more than half. Under the local PhyGenBench
evaluator, rewriting changes the score in 31.4\% of comparisons and the
decision in 18.6\%, 3 of the 5 ranks change with 7 of the 10 pairwise orders
preserved (4 and 7 for GPT-4o on the same scenarios), and the set-size
gains remain.

\begin{table}[!htb]
\centering
\small
\caption{Main results as reported in Section~\ref{sec:ps-wording-results}
and Figure~\ref{fig:ps-size} (Main study) and after rescoring in one fixed
evaluation environment (Rescored). VideoPhy-2 uses the same evaluator for
both, on all 375 comparisons. PhyGenBench compares the GPT-4o scores of the
main study with the deterministic local evaluator
of Appendix~\ref{sec:ps-app-qwen} on the 370 comparisons valid for both;
its ranking and set-size rows use the 14 scenarios that both score
completely. Changed, Mean $|\delta|$, crossings, and flips are defined as in
Table~\ref{tab:ps-main}; SE and Agreement are the set-size statistics of
Figure~\ref{fig:ps-size} at $K=1$ and $K=5$.}
\label{tab:ps-app-pinned}
\begin{tabular}{@{}lrrrr@{}}
\toprule
& \multicolumn{2}{c}{VideoPhy-2} & \multicolumn{2}{c}{PhyGenBench} \\
\cmidrule(lr){2-3}\cmidrule(lr){4-5}
& Main study & Rescored & GPT-4o & Local \\
\midrule
Physical score changed (\%) & 35.5 & 36.5 & 35.9 & 31.4 \\
Mean $|\delta|$ (\% of range) & 9.6 & 10.2 & 12.6 & 11.2 \\
PC threshold crossings (\%) & 17.6 & 21.3 & -- & -- \\
SA threshold crossings (\%) & 9.6 & 9.3 & -- & -- \\
Decision flips (\%) & 13.3 & 15.2 & 22.4 & 18.6 \\
PC changed, both $\mathrm{SA}\geq4$ (\%) & 34.8 & 34.1 & -- & -- \\
Joint flips, both $\mathrm{SA}\geq4$ (\%) & 13.8 & 18.8 & -- & -- \\
Ranks changed (of 5) & 4 & 4 & 4 & 3 \\
Pairwise orders preserved (of 10) & 7 & 7 & 7 & 7 \\
SE at $K=1$ / $K=5$ (\%) & 8.8 / 3.9 & 9.4 / 4.2 & 12.8 / 5.7 & 10.8 / 4.8 \\
Agreement at $K=1$ / $K=5$ (\%) & 49 / 78 & 47 / 76 & 62 / 84 & 63 / 82 \\
\bottomrule
\end{tabular}
\end{table}

\subsection{Semantic Adherence with a Fixed Caption}
\label{sec:ps-app-fixed-caption}

The joint-decision flips come from the videos, not from the caption in the
SA query. The VideoPhy-2 PC question does not contain the caption, but the
SA question does, so an SA change between the original video and a rewrite
video could come from the rewrite caption rather than from the video. To
separate the two, we scored all 450 VideoPhy-2 videos of the five models
again with the same evaluator revision, frame sampling (32
frames), greedy decoding, and prompt templates: PC of every video, SA of the
75 original videos with the original caption, and SA of the 375 rewrite
videos twice, with the rewrite caption as in the main study and with the
original caption. The videos are those of the main study
(Appendix~\ref{sec:ps-app-protocol}). All 1,275 queries returned valid
scores without retries, and 25 repeated queries gave identical results.
These are the rescored scores of Appendix~\ref{sec:ps-app-pinned}, and all
comparisons below use them; with them, rewriting changes the PC score in
36.5\% of comparisons (137 of 375), against 35.5\% in the main study.

\begin{table}[!htb]
\centering
\scriptsize
\caption{Semantic adherence of the rewrite videos with the rewrite caption
and with the original caption (75 rewrites per model, 375 in total). Joint
flips counts joint-decision flips relative to the original video. SA-only
flips remaining counts the SA-only flips under the rewrite caption that
remain joint flips under the original caption. The last two columns compare
the two captions on the same rewrite video: SA differs is the number of
videos whose SA score differs, and SA crosses the number whose SA decision
differs.}
\label{tab:ps-app-fixed-caption}
\begin{tabular}{lcccrr}
\toprule
& \multicolumn{2}{c}{Joint flips} & & \multicolumn{2}{c}{Between captions} \\
\cmidrule(lr){2-3}\cmidrule(lr){5-6}
Model & Rewrite caption & Original caption & SA-only flips remaining & SA differs & SA crosses \\
\midrule
CogVideoX-5B & 13 & 13 & 4 of 4 & 7 & 0 \\
SDXL+SVD-XT & 10 & 10 & 9 of 9 & 8 & 0 \\
Cosmos-Predict1-7B & 9 & 9 & 0 of 1 & 6 & 2 \\
Wan2.1-14B & 16 & 17 & 10 of 10 & 6 & 3 \\
HunyuanVideo-13B & 9 & 10 & 2 of 2 & 5 & 1 \\
\midrule
All models & 57 & 59 & 25 of 26 & 32 & 6 \\
\bottomrule
\end{tabular}
\end{table}

With the original caption, the joint decision flips for 59 of the 375
rewrites (15.7\% [7.7, 24.0]); with the rewrite caption, for 57 (15.2\%
[7.7, 23.2]); the difference is $-0.5$ points [$-1.9$, $0.5$]. With the
rewrite caption, 26 flips involve PC alone, 26 SA alone, and 5 both; with
the original caption, 26, 28, and 5. Of the 26 SA-only flips under the
rewrite caption, 25 remain flips under the original caption. SA crosses the
threshold for 35 rewrites (9.3\%) with the rewrite caption and for 37
(9.9\%) with the original caption, and differs from the original video for
94 (25.1\%) and 86 (22.9\%). The caption alone changes the SA score of a
rewrite video for 32 of the 375 videos (8.5\% [4.0, 14.4]) and moves it
across the threshold for 6 (1.6\% [0.5, 2.9]).
Table~\ref{tab:ps-app-fixed-caption} gives the counts per model. Fixing the
caption thus leaves the decision changes in place: they come from the
videos, not from the caption in the SA query.

\subsection{Pairwise Model Differences under the Two Protocols}
\label{sec:ps-app-pairwise}

Table~\ref{tab:ps-app-pairwise} reports, for all 10 model pairs of each
benchmark, the paired difference of scenario-level scores under the original
prompt alone and under the full six-prompt set, with 95\% scenario-cluster
bootstrap intervals (15 scenarios resampled with replacement, 10,000 draws).
A scenario-level score is the mean over the prompts used, and the model
aggregate is the official one, the VideoPhy-2 pass rate or the PhyGenBench
normalized final score. Under the original prompt, no pair is statistically
resolved on either benchmark; under the full prompt set, 1 pair is resolved
on VideoPhy-2 and 2 on PhyGenBench. The point order differs
between the two protocols for 3 of the 10 pairs on each benchmark, so 70\%
of the pairwise orderings are preserved; 2 of these 6 pairs are exact ties
under the original prompt. In every pair whose order differs, both intervals
contain zero, so none of the rank changes of Figure~\ref{fig:ps-ranking} is
statistically resolved.

\begin{table}[!htb]
\centering
\scriptsize
\caption{Paired scenario-level differences between models under the original
prompt alone and under the full six-prompt set, in percentage points of the
model aggregate (VideoPhy-2 pass rate; PhyGenBench normalized final score),
with 95\% scenario-cluster bootstrap intervals. A dagger ($\dagger$) marks a
difference that is statistically resolved, that is, whose interval excludes
zero. An asterisk ($*$) marks a pair whose point order differs between the
two protocols. Models are abbreviated CogVideoX-5B (Cog), SDXL+SVD-XT (SVD),
Cosmos-Predict1-7B (Cos), Wan2.1-14B (Wan), and HunyuanVideo-13B (Hun).}
\label{tab:ps-app-pairwise}
\begin{tabular}{@{}llrcrc@{}}
\toprule
& & \multicolumn{2}{c}{Original prompt} & \multicolumn{2}{c}{Full prompt set} \\
\cmidrule(lr){3-4}\cmidrule(lr){5-6}
Benchmark & Pair & $\Delta$ & 95\% CI & $\Delta$ & 95\% CI \\
\midrule
VideoPhy-2 & Cog $-$ Cos & $6.7$ & $[-20.0, 33.3]$ & $7.8$ & $[-7.8, 26.7]$ \\
 & Cog $-$ Hun$^{*}$ & $0.0$ & $[-26.7, 26.7]$ & $3.3$ & $[-11.1, 20.0]$ \\
 & Cog $-$ SVD$^{*}$ & $-13.3$ & $[-40.0, 13.3]$ & $1.1$ & $[-8.9, 10.0]$ \\
 & Cog $-$ Wan & $-6.7$ & $[-33.3, 20.0]$ & $-4.4$ & $[-14.4, 4.4]$ \\
 & Cos $-$ Hun & $-6.7$ & $[-20.0, 0.0]$ & $-4.4$ & $[-16.7, 6.7]$ \\
 & Cos $-$ SVD & $-20.0$ & $[-40.0, 0.0]$ & $-6.7$ & $[-22.2, 5.6]$ \\
 & Cos $-$ Wan & $-13.3$ & $[-33.3, 0.0]$ & $-12.2^{\dagger}$ & $[-25.6, -1.1]$ \\
 & Hun $-$ SVD & $-13.3$ & $[-40.0, 13.3]$ & $-2.2$ & $[-15.6, 11.1]$ \\
 & Hun $-$ Wan & $-6.7$ & $[-20.0, 0.0]$ & $-7.8$ & $[-17.8, 0.0]$ \\
 & SVD $-$ Wan$^{*}$ & $6.7$ & $[-20.0, 33.3]$ & $-5.6$ & $[-15.6, 4.4]$ \\
\addlinespace[2pt]
PhyGenBench & Cog $-$ Cos$^{*}$ & $-2.2$ & $[-13.3, 8.9]$ & $5.6$ & $[-3.3, 14.4]$ \\
 & Cog $-$ Hun & $-13.3$ & $[-26.7, 0.0]$ & $-3.3$ & $[-13.7, 5.9]$ \\
 & Cog $-$ SVD & $-8.9$ & $[-24.4, 6.7]$ & $-4.1$ & $[-14.1, 5.2]$ \\
 & Cog $-$ Wan & $-2.2$ & $[-15.6, 13.3]$ & $-0.7$ & $[-11.1, 9.6]$ \\
 & Cos $-$ Hun & $-11.1$ & $[-22.2, 0.0]$ & $-8.9^{\dagger}$ & $[-17.4, -1.5]$ \\
 & Cos $-$ SVD & $-6.7$ & $[-17.8, 4.4]$ & $-9.6^{\dagger}$ & $[-15.6, -4.1]$ \\
 & Cos $-$ Wan$^{*}$ & $0.0$ & $[-15.6, 15.6]$ & $-6.3$ & $[-17.0, 4.1]$ \\
 & Hun $-$ SVD$^{*}$ & $4.4$ & $[-6.7, 15.6]$ & $-0.7$ & $[-10.0, 8.9]$ \\
 & Hun $-$ Wan & $11.1$ & $[0.0, 24.4]$ & $2.6$ & $[-5.2, 11.1]$ \\
 & SVD $-$ Wan & $6.7$ & $[-6.7, 20.0]$ & $3.3$ & $[-7.8, 14.4]$ \\
\bottomrule
\end{tabular}
\end{table}

\subsection{Dispersion and Mean Shift}

Let $y_{sk}$ be the normalized physical score of scenario $s$ for prompt
$k$, with $k=0$ the original and $k=1,\ldots,5$ the rewrites. We define
\[
\mathrm{NPV}_s=4\,\mathrm{Var}_{k}(y_{sk}),\qquad
\mathrm{NMS}_s=\frac{1}{5}\sum_{k=1}^{5}y_{sk}-y_{s0},\qquad
\mathrm{ANMS}_s=|\mathrm{NMS}_s|,
\]
where the factor four normalizes the maximum variance on $[0,1]$ to one.
NMS is the signed shift of the rewrite mean from the original score, and
ANMS is its magnitude. Table~\ref{tab:ps-app-normalized} averages these over
scenarios. Signed shifts are small while dispersion is substantial, which
confirms that positive and negative changes cancel in aggregate means.

\begin{table}[!htb]
\centering
\caption{Dispersion (NPV), signed mean shift (NMS), and absolute mean shift
(ANMS) of the physical score across each prompt set, averaged over
scenarios.}
\label{tab:ps-app-normalized}
\begin{tabular}{llrrr}
\toprule
Benchmark & Model & NPV & NMS & ANMS \\
\midrule
VideoPhy-2 & CogVideoX-5B & 0.057 & 0.027 & 0.120 \\
 & SDXL+SVD-XT & 0.056 & 0.017 & 0.083 \\
 & Cosmos-Predict1-7B & 0.032 & 0.057 & 0.077 \\
 & Wan2.1-14B & 0.045 & 0.030 & 0.050 \\
 & HunyuanVideo-13B & 0.053 & -0.037 & 0.090 \\
\addlinespace[2pt]
PhyGenBench & CogVideoX-5B & 0.069 & 0.062 & 0.124 \\
 & SDXL+SVD-XT & 0.080 & 0.004 & 0.120 \\
 & Cosmos-Predict1-7B & 0.113 & -0.031 & 0.120 \\
 & Wan2.1-14B & 0.081 & 0.044 & 0.098 \\
 & HunyuanVideo-13B & 0.103 & -0.058 & 0.111 \\
\bottomrule
\end{tabular}
\end{table}

\subsection{Scenario-Level Score Distributions}

\begin{figure}[!htb]
\centering
\includegraphics[width=0.99\linewidth]{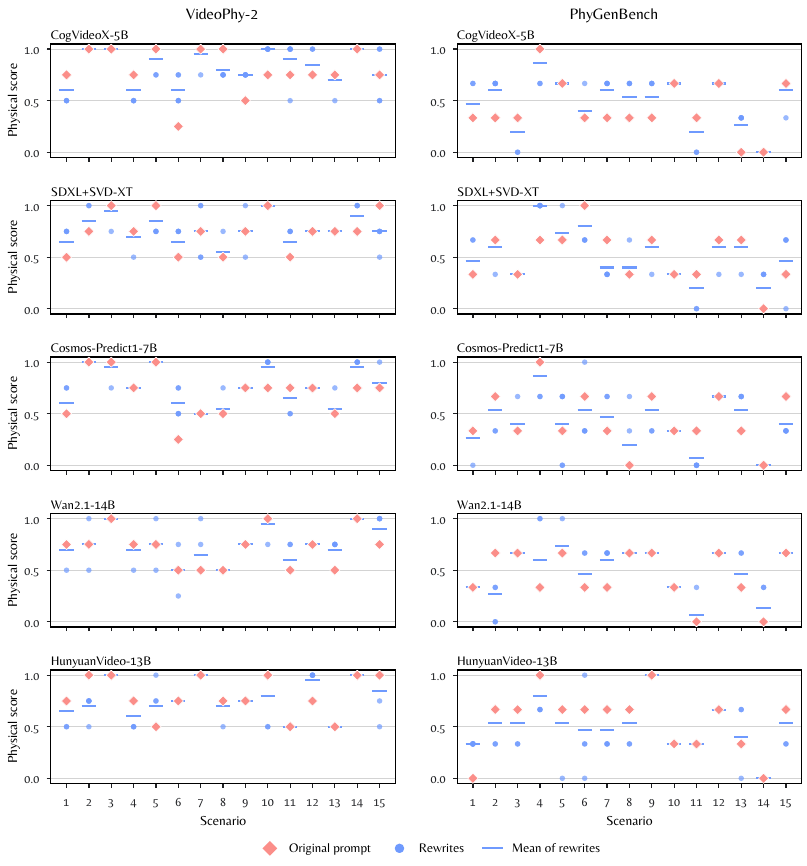}
\caption{Physical scores of all 900 videos by scenario. Diamonds are the
original prompts, circles the five rewrites, and horizontal lines the mean
of the rewrites. Scenarios are numbered within each benchmark.}
\label{fig:ps-app-distributions}
\end{figure}

Figure~\ref{fig:ps-app-distributions} shows the physical score of every
video by scenario, model, and benchmark. Rewrites frequently straddle the
original prompt's score on both sides, and the scenarios with the largest
spread differ between models, so no single scenario or model drives the
aggregate sensitivity.

\subsection{Which Rewrites and Models Are Affected}
\label{sec:ps-app-rewrite-types}

\paragraph{Types of rewrites.}
We labeled each of the 150 rewrites by the changes it makes to the original
prompt: a verb replaced by a synonym, another word replaced by a synonym, a
change between active and passive voice, a reordering of words or phrases,
or another change of grammatical form (tense or aspect, participle or finite
clause, noun or verb form, article or connective). The labels were assigned
by reading each rewrite against its original, before the scores of
individual rewrites were inspected. A rewrite can make
several changes, so Table~\ref{tab:ps-app-rewrite-types} lists the rewrites
that make one change only and those that combine several separately. No type
is consistently more likely to change the physical score: the rates lie
between 20.0\% and 43.3\%, and the type with the highest rate
on VideoPhy-2 has the lowest on PhyGenBench. A cell contains 15 to 115
comparisons, so we do not test differences between types. The size of the
change does not matter either: rewrites that differ from the original in one
word change the score in 35.0\% of comparisons on VideoPhy-2 (20
rewrites) and in 40.0\% on PhyGenBench (29 rewrites), against
35.6\% and 33.0\% for larger rewrites.

\begin{table}[!htb]
\centering
\small
\caption{Share of comparisons in which the physical score changes, by type
of rewrite, with the number of rewrites in parentheses; each rewrite gives
one comparison per model.}
\label{tab:ps-app-rewrite-types}
\begin{tabular}{@{}llrr@{}}
\toprule
Type of change & Example & VideoPhy-2 & PhyGenBench \\
\midrule
Verb replaced by a synonym & placed $\rightarrow$ set & 37.4\% (23) & 43.3\% (18) \\
Other word replaced by a synonym & gradually $\rightarrow$ steadily & 33.3\% (6) & 39.0\% (21) \\
Active or passive voice & checks $\rightarrow$ is checked by & 36.7\% (6) & 26.7\% (3) \\
Words or phrases reordered & gently placed $\rightarrow$ placed gently & 30.0\% (8) & 35.0\% (8) \\
Other change of grammatical form & are floating $\rightarrow$ float & 40.0\% (8) & 20.0\% (5) \\
Several types combined & & 34.2\% (24) & 31.0\% (20) \\
\midrule
All rewrites & & 35.5\% (75) & 35.7\% (75) \\
\bottomrule
\end{tabular}
\end{table}

\paragraph{Changes do not coincide across models.}
If the sensitivity were a property of particular rewrites, a rewrite that
changes the score of one model would tend to change that of the others. We
count the pairs of models whose scores are both changed by the same rewrite
(84 on VideoPhy-2 and 115 on PhyGenBench) and compare the count
with its distribution when the five rewrites of each scenario are permuted
independently for each model (10,000 permutations). The observed counts are
not larger than under permutation ($p=0.99$ and $p=0.30$), so
which rewrite changes the score differs from model to model.

\paragraph{Models.}
Every model is affected on both benchmarks (Table~\ref{tab:ps-main}). Four
of them are diffusion transformers of 5B to 14B parameters (CogVideoX-5B,
Cosmos-Predict1-7B, Wan2.1-14B, and HunyuanVideo-13B); SDXL+SVD-XT is based
on U-Nets, and its text prompt conditions only the image that the video
model then animates. The sensitivity is thus not specific to one
architecture or model size.

\FloatBarrier
\section{Prompt Set Size}
\label{sec:ps-app-size}

The split-half check of Section~\ref{sec:ps-size-results} compares two
evaluations that use disjoint halves of each scenario's prompts (three
prompts each). They differ in scenario score by 6.4\% and 8.5\% of the score
range on VideoPhy-2 and PhyGenBench and agree on 67\% and 74\% of pairwise
model orderings, against 9.8\% and 13.5\% and 45\% and 57\% for two
evaluations that each use a different single prompt.

\begin{figure}[!htb]
\centering
\includegraphics[width=0.99\linewidth]{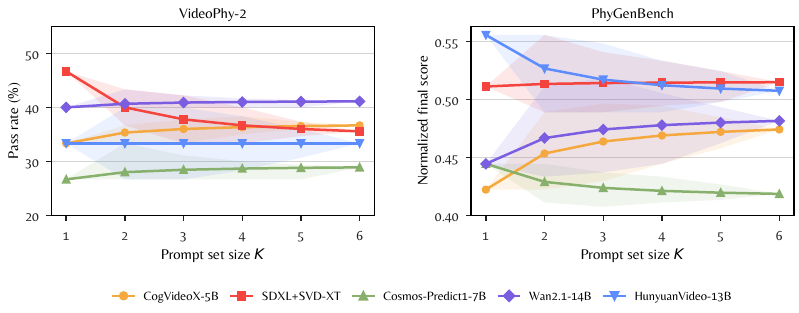}
\caption{Model scores as a function of the prompt set size $K$. Lines are
the means over all subsets of size $K$ that include the original prompt, and
bands span the minimum and maximum over those subsets. Axes are
independently scaled.}
\label{fig:ps-app-size-paths}
\end{figure}

\begin{figure}[!htb]
\centering
\includegraphics[width=0.99\linewidth]{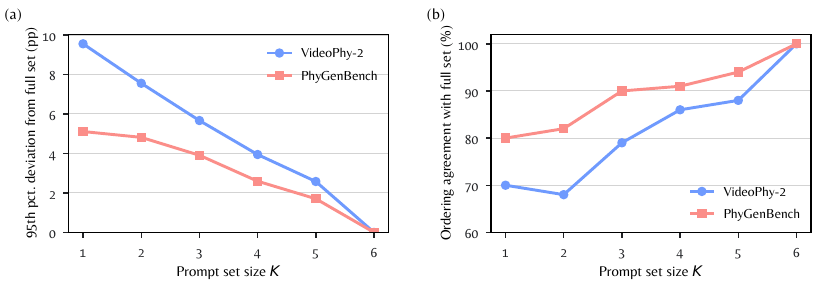}
\caption{Finite-pool diagnostic over all subsets of size $K$ that include
the original prompt. (a) 95th percentile of the deviation of model scores
from the full six-prompt set, in percentage points. (b) Mean agreement of
pairwise model orderings with the full set. At $K=5$ the agreement is
88.0\% on VideoPhy-2 and 94.0\% on PhyGenBench, and the 95th-percentile
deviation is 2.6 and 1.7 percentage points.}
\label{fig:ps-app-size-reference}
\end{figure}

Figure~\ref{fig:ps-app-size-paths} shows how each model's score changes as
the prompt set grows, and Figure~\ref{fig:ps-app-size-reference} the
complementary finite-pool diagnostic: subsets of size $K$ that always
include the original prompt, drawn without replacement, and compared with the
full six-prompt set. In that diagnostic, agreement at $K=6$ is exact by
construction, so it measures the cost of omitting observed rewrites rather
than the uncertainty of the estimate, which Figure~\ref{fig:ps-size}
addresses. Several adjacent models are separated by margins smaller than the
range of subset means, which is why rankings converge more slowly than
scores.

\FloatBarrier
\section{Independently Constructed Prompt Set}
\label{sec:ps-app-independent}

\paragraph{Construction.}
The second prompt set uses the rewriting model and instruction of
Appendix~\ref{sec:ps-app-prompts}. As for the first set, each request to
the rewriter contains only the original prompt, so the second set is generated
without knowledge of the first. Candidates pass the same automatic filters, exact
duplicates of the original prompt or of any first-set rewrite are removed,
and the three language-model judges must all accept a candidate as
equivalent. Of 1,008 candidates, 479 pass the filters and 469 are accepted
by all judges. Five are selected per scenario, preferring candidates whose
token edit distance to the nearest prompt of the first set is largest; all
30 scenarios reach five. The selected rewrites are on average 3.6 tokens from
the nearest first-set prompt, whereas first-set rewrites are 2.7 tokens from
their original. The second set is thus generated independently of the
first; every candidate is accepted by all three judges before it is
eligible, and selection prefers candidates far from the first set to avoid
near-copies of it. The second set thus replicates the first with the
same rewriting procedure; the additional rules only ensure that its rewrites
are validated and new.

\paragraph{Generation and scoring.}
CogVideoX-5B and Wan2.1-14B generate one video per new rewrite with the
settings and seeds of the main study (300 videos), and both evaluators score
them as in the main study. All videos are retained, including five
near-uniform CogVideoX-5B videos of one PhyGenBench scenario.

\paragraph{Results.}
Table~\ref{tab:ps-app-independent} compares the five first-set rewrites (A)
with the five second-set rewrites (B) of each scenario. The random-split
reference pools the ten scores of each scenario, splits them into two
groups of five at random, and averages the resulting set difference over
scenarios (10,000 splits); $p$ is the fraction of splits with a difference at
least as large as the observed one. The one combination with a larger
difference is Wan2.1-14B on PhyGenBench. Rescoring its set A with the hosted
Stages 2 and 3 under the same setup as set B (Stage 1 is deterministic and
was reused) changes 8 of the 90 final scores, none of them for the 15 original-prompt
videos, and leaves the set difference at 10.2\% [5.8, 15.1] against a
random-split reference of 6.9 ($p=0.04$), so it does not come from the time
between the two scorings; Table~\ref{tab:ps-app-independent} uses the
set-A scores of the main study. Benchmark
scores change little between the sets: from 4.31 to 4.24 (CogVideoX-5B) and
from 3.99 to 3.97 (Wan2.1-14B) in mean PC score, from 37.3\% to 40.0\% and from
41.3\% to 40.0\% in VideoPhy-2 joint pass rate, and from 1.45 to 1.52 and from
1.47 to 1.40 in mean PhyGenBench score. The two models are close on both
benchmarks: the CogVideoX-5B minus Wan2.1-14B difference in joint pass rate is
$-4.0$ points [$-10.7$, 1.3] on set A and 0.0 [$-8.0$, 8.0] on set B, and in
PhyGenBench score $-0.01$ [$-0.33$, 0.31] and 0.12 [$-0.35$, 0.55], so
neither set resolves their order. Restricting the analysis to the 24
scenarios in which every second-set rewrite is at least two tokens from the
first set leaves the scenario-level differences within 1.5 percentage points
of those in Table~\ref{tab:ps-app-independent}.

\paragraph{Calibration.}
The uncertainty estimated from the first set predicts the second. For each
scenario, model, and metric, the predicted standard deviation of the
difference between the two five-prompt means is $\sqrt{2s^{2}/5}$, where
$s^{2}$ is the within-scenario sample variance of the five first-set
rewrites, pooled over the 15 scenarios of the model and metric. The
reference values are obtained by splitting the ten rewrites of each
scenario into two groups of five at random (10,000 splits). At the
benchmark level, all six model--metric differences lie within one predicted
standard deviation ($|z|$ from 0.16 to 0.94). At the scenario level, pooled
over the six model--metric combinations, 66\% and 88\% of scenarios fall
within the 68\% and 95\% prediction intervals, against 72\% and 93\% for
random splits, and the mean absolute difference is 0.98 times its
prediction against 0.81 for random splits; the differences larger than
predicted come from PhyGenBench.

\begin{table}[!htb]
\centering
\small
\caption{First (A) versus independently constructed second (B) prompt set.
\emph{Changed}: fraction of rewrites whose result differs from that of the
original prompt. \emph{Single}: mean absolute difference between one prompt
of A and one of B, over all 25 pairs. \emph{Set}: absolute difference between
the five-prompt means of A and B, with a 95\% scenario bootstrap interval.
\emph{Random split}: the same difference expected when the ten prompts of a
scenario are split into two groups at random. Differences are averaged over
the 15 scenarios of a benchmark, in percent of the score range.}
\label{tab:ps-app-independent}
\begin{tabular}{@{}llcccccc@{}}
\toprule
& & \multicolumn{2}{c}{Changed (\%)} & \multicolumn{4}{c}{Difference between sets (\% of range)} \\
\cmidrule(lr){3-4}\cmidrule(l){5-8}
Metric & Model & A & B & Single & Set & Random split & $p$ \\
\midrule
VideoPhy-2 PC & CogVideoX-5B & 53.3 & 36.0 & 11.1 & 7.0 [3.7, 11.7] & 5.8 & 0.23 \\
 & Wan2.1-14B & 26.7 & 26.7 & 9.5 & 3.7 [2.0, 5.3] & 5.8 & $>$0.99 \\
VideoPhy-2 joint & CogVideoX-5B & 17.3 & 17.3 & 12.3 & 10.7 [4.0, 18.7] & 8.2 & 0.28 \\
 & Wan2.1-14B & 20.0 & 24.0 & 17.9 & 9.3 [4.0, 16.0] & 11.4 & 0.90 \\
PhyGenBench & CogVideoX-5B & 37.3 & 42.7 & 16.1 & 9.3 [4.9, 14.2] & 7.8 & 0.24 \\
 & Wan2.1-14B & 24.0 & 25.3 & 12.7 & 10.2 [6.2, 14.7] & 6.5 & 0.02 \\
\bottomrule
\end{tabular}
\end{table}

\FloatBarrier
\section{Agreement with Human Rankings}
\label{sec:ps-app-human-sets}

\subsection{Human Ranking of Three Models}

\paragraph{Design.}
Four raters other than the author compared videos of SDXL+SVD-XT, Wan2.1-14B,
and CogVideoX-5B on VideoPhy-2. We chose these models because the two
rankings of Figure~\ref{fig:ps-ranking} disagree on their order: by pass
rate, the original prompt ranks them SDXL+SVD-XT, Wan2.1-14B, CogVideoX-5B
(46.7\%, 40.0\%, 33.3\%), and the six-prompt set Wan2.1-14B, CogVideoX-5B,
SDXL+SVD-XT (41.1\%, 36.7\%, 35.6\%). For each of the 15 scenarios, the
raters judged the original prompt and two of its five rewrites, drawn at
random, and for each prompt the three model pairs: 135 pairs of videos per
rater and 540 judgments in total. The two videos of a pair thus differ only
in the model. A pair was shown with the original scenario
description and the question ``Which video better shows the described event
in a physically plausible way?'', which covers both parts of the pass
decision; the answers were the first video, the second video, or no clear
difference. The raters did not know which model generated a video, whether
its prompt was the original or a rewrite, or any score. The order of the
pairs and the side of each video were randomized per rater. The design and
the analysis were fixed before any judgment was collected.

\paragraph{Rater agreement.}
Two raters prefer the same video in 78\% to 86\% of the pairs in which both
choose one, and Krippendorff's $\alpha$ over the three answers is 0.53. All
raters answered ``no clear difference'' on four additional pairs that showed
the same video twice.

\paragraph{The prompt-set ranking agrees with the human ranking.}
A Bradley--Terry model with ties \citep{davidson_ties}, fitted to the
judgments of Table~\ref{tab:ps-app-human-sets}, ranks the models Wan2.1-14B,
CogVideoX-5B, SDXL+SVD-XT. When scenarios are resampled, SDXL+SVD-XT is last
in 99.9\% of 10,000 draws, and its difference to each of the other models has
a 95\% interval that excludes zero; the order of Wan2.1-14B and CogVideoX-5B
is not resolved. The prompt-set ranking thus orders both resolved pairs as
the raters do, and the original-prompt ranking neither. The result is the
same when any one rater is left out, without pairs that contain a nearly
uniform video (Appendix~\ref{sec:ps-app-near-uniform}), with the rescored
evaluator scores of Appendix~\ref{sec:ps-app-pinned}, and when the prompt set
uses only the three rewrites that the raters did not see.

\begin{table}[!htb]
\centering
\small
\caption{Pairwise human judgments on VideoPhy-2 over 15 scenarios, three
prompts per scenario, and four raters (180 comparisons per model pair).}
\label{tab:ps-app-human-sets}
\begin{tabular}{@{}lrrr@{}}
\toprule
Pair (first vs.\ second) & First preferred & Second preferred & No clear difference \\
\midrule
Wan2.1-14B vs.\ SDXL+SVD-XT & 131 & 44 & 5 \\
CogVideoX-5B vs.\ SDXL+SVD-XT & 125 & 47 & 8 \\
Wan2.1-14B vs.\ CogVideoX-5B & 102 & 71 & 7 \\
\bottomrule
\end{tabular}
\end{table}

\paragraph{Agreement per scenario.}
Under the pass decision, the evaluator orders a model pair within a scenario
as the raters do in 57\% of cases with the original prompt and in 65\% with
the prompt set, with evaluator ties counted as half. The difference of 8
points has a 95\% interval of [0, 18] and is not significant (exact sign-flip
test over scenarios, $p=0.25$).

\paragraph{Human preferences change across equivalent prompts.}
For the same scenario and model pair, the raters' mean preference varies
across the three prompts more than when each rater's three judgments are
exchanged at random (permutation test, $p<0.001$), and their majority
preference differs between prompts in 20 of the 45 scenario--model pairs. A
human evaluation with one prompt per scenario therefore has the same
limitation as an automatic one.

\paragraph{Limits.}
With the PC score alone, both protocols rank CogVideoX-5B first and
Wan2.1-14B last, and each agrees with the raters on one of the three pairs.
On single pairs of videos, the evaluator's order matches the rater majority
in 55\% of cases under the pass decision. The study covers three models on
one benchmark with four raters.

\subsection{Prompts and Scenarios at a Fixed Budget}
\label{sec:ps-app-budget}

\paragraph{Procedure.}
We compare ways of spending a number of videos by how often the resulting
ranking of the three models equals the human ranking. An evaluation uses $S$
of the 15 VideoPhy-2 scenarios and, for each of them, $K$ of its six
prompts, shared by the three models, and ranks the models by their pass rate
over the $S\times K$ videos. For a pair $(S,K)$, every possible evaluation is
counted with equal weight, exactly and without sampling, by dynamic
programming over the scenarios; a tie between models is split evenly over
the rankings it allows. The prompts of a scenario are drawn with
replacement, as in the set-size analysis of Section~\ref{sec:ps-size-results},
so that the six observed prompts stand for a sample of the valid
descriptions; the scenarios are drawn without replacement. We report the
share of evaluations whose ranking equals the human ranking, the mean
Kendall distance to it (the number of model pairs ordered differently, from
0 to 3), and the share that rank SDXL+SVD-XT last, the part of the human
ranking that the raters resolve. A ranking drawn at random gives 16.7\%, a
distance of 1.5, and 33.3\%.

\begin{table}[!htb]
\centering
\small
\caption{Agreement with the human ranking of three models on VideoPhy-2 for
evaluations with $S$ scenarios and $K$ prompts per scenario. Videos is the
number of videos per model; Tie is the share of evaluations in which at
least two models have the same pass rate.}
\label{tab:ps-app-budget}
\begin{tabular}{@{}rcrrrr@{}}
\toprule
Videos & $S\times K$ & Human ranking & Mean distance & SDXL+SVD-XT last & Tie \\
\midrule
15 & $15\times1$ & 32.4\% & 1.01 & 47.1\% & 67.4\% \\
\addlinespace[2pt]
30 & $5\times6$ & 31.6\% & 1.06 & 46.5\% & 42.9\% \\
30 & $10\times3$ & 35.9\% & 0.92 & 49.8\% & 44.4\% \\
30 & $15\times2$ & 39.8\% & 0.82 & 52.6\% & 47.6\% \\
\addlinespace[2pt]
45 & $15\times3$ & 45.2\% & 0.70 & 56.2\% & 36.7\% \\
60 & $15\times4$ & 49.4\% & 0.62 & 58.8\% & 29.7\% \\
75 & $15\times5$ & 52.8\% & 0.55 & 60.8\% & 24.8\% \\
\bottomrule
\end{tabular}
\end{table}

\paragraph{Results.}
With all 15 scenarios, every added prompt moves the evaluation toward the
human ranking: its share rises from 32.4\% with one prompt to 52.8\% with
five, and the mean distance falls from 1.01 to 0.55
(Table~\ref{tab:ps-app-budget}). At 30 videos per model, more scenarios with
fewer prompts are slightly and consistently better (31.6\%, 35.9\%, and
39.8\% for 5, 10, and 15 scenarios). The same holds when the scenarios are
also drawn with replacement, so that their choice is a source of error as
well: one prompt on 30 scenarios then gives 36.8\%, against 34.8\% for two
prompts on 15. More prompts are therefore the way to improve an evaluation
whose scenarios are fixed, not a better use of a budget than further
scenarios.

\paragraph{The original prompts as a single-prompt evaluation.}
The original prompts are one of the evaluations with one prompt per
scenario. Among all of them, the ranking that the original prompts give
(SDXL+SVD-XT, Wan2.1-14B, CogVideoX-5B) occurs in 11.0\%, and SDXL+SVD-XT is
first in 18.3\%, so this ranking is an uncommon but regular outcome of
evaluating with a single prompt.

\paragraph{Limits.}
No allocation is stable: over all 90 videos per model, Wan2.1-14B passes 37,
CogVideoX-5B 33, and SDXL+SVD-XT 32, so that one video decides the order of
the last two; an evaluation orders them as the raters do in 55.3\% of cases
with one prompt and in 62.6\% with five. The analysis covers three models, a
pool of 15 scenarios with six prompts each, and one video per prompt, and
the raters resolve two of the three model pairs.

\FloatBarrier
\section{Source of the Sensitivity}
\label{sec:ps-app-source}

This section collects the evidence behind
Section~\ref{sec:ps-attribution-results}: the repeatability of the
evaluators, the stages of the PhyGenBench evaluator, a fully repeatable local
replacement for its hosted stages, and the human study.

\subsection{Evaluator Repeatability}
\label{sec:ps-app-repeat}

The repeat study of Section~\ref{sec:ps-attribution-results} scores every
video five times with the released evaluator settings: the
VideoPhy-2 checkpoint \texttt{videophy\_2\_auto} with greedy decoding, and
for PhyGenBench the same procedure as in the main study (VQAScore in Stage 1;
GPT-4o \texttt{gpt-4o-2024-05-13} in Stages 2 and 3, with the compact
Stage-2 prompt for the two scenarios that use it). Eight
PhyGenBench videos had at least one failed hosted call across their 25
stage evaluations and are excluded from the repeat statistics; no
VideoPhy-2 evaluation failed. Intervals are 95\% scenario-cluster bootstrap
intervals over 10,000 draws.

\begin{table}[!htb]
\centering
\small
\caption{Evaluator repeatability versus the effect of rewriting. Every
video is scored five times with identical inputs. \emph{Unstable videos} is
the fraction of videos whose score is not the same in all five evaluations
(450 videos on VideoPhy-2; 127 on PhyGenBench after excluding 8 with a
failed hosted call). The last two columns give the mean absolute score
change, in percent of the score range, on the 40 score-changed pairs per
benchmark that were sampled for the repeat study, independently of the
human study (Appendix~\ref{sec:ps-app-human}). The two
columns report the change between two evaluations of the same video, and
between the original and the rewrite video at the same seed.}
\label{tab:ps-repeat}
\begin{tabular}{@{}llccc@{}}
\toprule
& & & \multicolumn{2}{c}{Mean score change (\%)} \\
\cmidrule(l){4-5}
Evaluator & Component & \shortstack{Unstable\\videos (\%)} & \shortstack{Same video,\\re-scored} & \shortstack{Original\\vs.\ rewrite} \\
\midrule
VideoPhy-2 & PC & 0.0 & 0.0 & 27.6 \\
 & SA & 0.0 & 0.0 & 6.4 \\
\addlinespace[2pt]
PhyGenBench & Stage 1 (VQAScore) & 0.0 & 0.0 & 22.1 \\
 & Stage 2 (GPT-4o) & 17.3 & 2.7 & 19.2 \\
 & Stage 3 (GPT-4o) & 24.4 & 8.2 & 40.4 \\
 & Final score & 18.9 & 4.2 & 35.0 \\
\bottomrule
\end{tabular}
\end{table}

Table~\ref{tab:ps-repeat} summarizes the comparison. Over five repeats, the PhyGenBench final score changed for 18.9\%
[11.7, 25.9] of videos and the diagnostic decision for 11.8\% [5.0, 19.2];
the Stage-3 score changed for 24.4\% [14.8, 34.7] and the Stage-2 score for
17.3\% [8.4, 27.4]. The mean absolute difference between repeats is 3.0\%
[1.8, 4.2] of the score range for the final score and 6.5\% [3.8, 9.4] for
Stage 3. The comparison of the repeat variation with the rewrite effect uses
40 score-changed pairs per benchmark that were sampled for the repeat study;
this sample was drawn independently of the human study
(Appendix~\ref{sec:ps-app-human}), and the two share 27 of their 80 pairs. On these 40 pairs per benchmark, the
inverse-probability-weighted repeat and rewrite mean absolute differences
are 4.2\% [2.1, 6.3] against 35.0\% [33.3, 37.2] for the final score and
8.2\% [3.4, 13.6] against 40.4\% [22.9, 56.7] for Stage 3. On VideoPhy-2,
all 2,250 PC and SA evaluations reproduced the first repeat exactly, so
the corresponding repeat statistics are zero; a degenerate bootstrap
interval does not bound unobserved disagreement.

Scoring all 450 VideoPhy-2 videos in the environment of the repeat study
reproduces every qualitative result, although it changes 25 of the 450
PC scores (Appendix~\ref{sec:ps-app-pinned}). All
analyses in the main text use the main-study scores.

\subsection{PhyGenBench Evaluator Stages and Route}
\label{sec:ps-app-stages}

Table~\ref{tab:ps-app-stage-variance} reports, for each stage of the
PhyGenBench evaluator, the variance of its score across the six videos of a
scenario, averaged over scenarios. Table~\ref{tab:ps-app-route} repeats the
main measurements on the 13 scenarios evaluated with the released Stage-2
procedure.

\begin{table}[!htb]
\centering
\small
\caption{Within-scenario variance of PhyGenBench stage scores (all on the
$0$--$3$ scale). The video-level stage varies most for every model.}
\label{tab:ps-app-stage-variance}
\begin{tabular}{lrrrr}
\toprule
Model & Stage 1 (single frame) & Stage 2 (multi-frame) & Stage 3 (video) & Final \\
\midrule
CogVideoX-5B & 0.250 & 0.441 & \textbf{0.535} & 0.156 \\
SDXL+SVD-XT & 0.228 & 0.370 & \textbf{0.596} & 0.180 \\
Cosmos-Predict1-7B & 0.156 & 0.170 & \textbf{0.670} & 0.254 \\
Wan2.1-14B & 0.202 & 0.259 & \textbf{0.496} & 0.181 \\
HunyuanVideo-13B & 0.128 & 0.148 & \textbf{0.604} & 0.231 \\
\bottomrule
\end{tabular}
\end{table}

\begin{table}[!htb]
\centering
\scriptsize
\caption{PhyGenBench results on the 13 scenarios evaluated with the released
Stage-2 procedure (65 rewrites per model). Mean $|\delta|$ and Set range are
percentages of the score range; Flip uses the diagnostic threshold.}
\label{tab:ps-app-route}
\begin{tabular}{lrrrrrr}
\toprule
Model & Mean $|\delta|$ & Set range & Changed & Flip & Stage 2 var. & Stage 3 var. \\
\midrule
CogVideoX-5B & 13.3\% & 25.6\% & 40.0\% & 27.7\% & 0.509 & 0.532 \\
SDXL+SVD-XT & 13.3\% & 33.3\% & 40.0\% & 21.5\% & 0.410 & 0.652 \\
Cosmos-Predict1-7B & 16.4\% & 35.9\% & 47.7\% & 30.8\% & 0.197 & 0.744 \\
Wan2.1-14B & 10.3\% & 23.1\% & 24.6\% & 21.5\% & 0.282 & 0.442 \\
HunyuanVideo-13B & 13.8\% & 33.3\% & 38.5\% & 23.1\% & 0.171 & 0.679 \\
\midrule
All models & 13.4\% & 30.3\% & 38.2\% & 24.9\% & -- & -- \\
\bottomrule
\end{tabular}
\end{table}

\subsection{A Local Evaluator for the Hosted PhyGenBench Stages}
\label{sec:ps-app-qwen}

To separate prompt sensitivity from the variation of hosted model calls, we
re-evaluate all 450 PhyGenBench videos with Stages 2 and 3 judged by
Qwen3.6-27B instead of GPT-4o. The model runs locally in BF16 with greedy
decoding on one H100, without its extended reasoning mode, and receives
exactly the same frames, questions, scenario-specific rubrics, and Stage-2
prompt variant as GPT-4o for each video; the instructions to reason step by step
and to justify the choice are kept. Stage 1 is taken from the main study for
both evaluators, and the final score is computed as before. Five of the 3,688
requests exceeded the output limit and are treated as missing rather than as
scores.

\begin{table}[!htb]
\centering
\small
\caption{PhyGenBench with hosted GPT-4o or local Qwen3.6-27B in Stages 2 and
3. Repeat variation uses five evaluations of the 126 videos scored completely
by both evaluators. Prompt sensitivity uses the 360 original-to-rewrite
comparisons that are valid for both and exclude the flagged prompt pairs.}
\label{tab:ps-app-qwen}
\begin{tabular}{lrr}
\toprule
& GPT-4o & Qwen3.6-27B \\
\midrule
Videos whose final score changes across five evaluations & 19.0\% & 0.0\% \\
Videos whose Stage-3 score changes across five evaluations & 24.6\% & 0.0\% \\
\addlinespace[2pt]
Rewrites that change the final score & 36.1\% & 31.4\% \\
Rewrites that flip the diagnostic decision & 23.1\% & 18.9\% \\
\bottomrule
\end{tabular}
\end{table}

Table~\ref{tab:ps-app-qwen} compares the two evaluators. Under Qwen, rewriting
changes the Stage-2 score in 23.1\% and the Stage-3 score in 32.5\% of the
comparisons, so the video-level stage is again the more sensitive one. Of the
360 comparisons, 58 change under both evaluators (53 in the same direction),
55 only under Qwen, 72 only under GPT-4o, and 175 under neither. Across
videos, the two evaluators assign the same final score in 66.7\% of cases
(75.3\% in Stage 2 and 59.2\% in Stage 3); this agreement describes how
similar the evaluators are and is not a measure of correctness. Exchanging
the model also exchanges the deployment, so the absence of repeat variation
is consistent with the variation of GPT-4o originating in the hosted service
but does not isolate its cause.

\subsection{Human Video Evaluation}
\label{sec:ps-app-human}

\paragraph{Items.}
The questionnaire contains 100 pairs of videos. Eighty are original/rewrite
pairs whose physical score in the main study differs (VideoPhy-2 PC or
PhyGenBench final score), 40 per benchmark, drawn by random sampling without
replacement within each benchmark and two model groups (CogVideoX-5B and
SDXL+SVD-XT; the other three models). Pairs that involve one of the four
flagged rewrites of Appendix~\ref{sec:ps-app-prompts}, for any model, or
contain a near-uniform video (Appendix~\ref{sec:ps-app-near-uniform}) are not
eligible. Ten further pairs, five per benchmark, are drawn in the same way
from the original/rewrite pairs whose score does not differ. Six are
constructed control pairs: short animations of a bouncing ball, an undriven
pendulum, and a collision of equal masses, in which one video follows the
physical trajectory and the other injects energy or violates the
conservation of momentum, with camera, scene, and initial conditions
matched; the author confirmed each difference visually. Four pairs show the
same video twice. All pairs were fixed before any rating was collected.

\paragraph{Task.}
For each pair, raters see the two videos side by side together with the
original scenario description, and answer two questions: whether the videos
realize the described scenario (both, only one, neither, or cannot judge),
and which video is physically more plausible (the same, the first, the
second, or cannot judge). ``The same'' means no apparent difference in
physical plausibility; it requires neither identical trajectories nor that
both videos are correct. Raters do not see the model, the prompts used for
generation, which video came from the rewrite, or any score. The order of the
pairs and the side of each video are randomized per rater.

\paragraph{Raters and aggregation.}
Four raters judged all 100 pairs. By their own declaration, none of them is the author or had seen the
questionnaire, its pilot, or the control pairs before. A pair is assigned a
judgment if at least three of the four raters give the same answer; answers
of ``cannot judge'' remain in the denominator, and pairs without such a
majority are reported as such. The bottom bar of Figure~\ref{fig:ps-human}
uses the 32 pairs in which a majority judged both videos to show the
described event.

\paragraph{Additional results.}
The share of score-changed pairs judged equally plausible is 51\% with a
95\% Wilson interval of [40, 62], and [38, 67] when scenarios are resampled
within each benchmark with population weights. Of the 320 individual
ratings of these pairs, 183 judge the two videos the same, 50 prefer the
video with the higher score, 35 the other video, and 52 cannot judge.
Leaving out one rater at a time, with a majority then requiring two of three
raters, yields 43 to 50 equally plausible pairs out of 80 and 4 to 9 pairs
with the evaluator's preference. Of the ten pairs with unchanged scores, seven
are judged the same, one different, and two have no majority. On the six
control pairs, 23 of 24 ratings identify the incorrect video, and on the
identical pairs, 15 of 16 ratings are same and one cannot judge. The controls
are animations with salient violations and are easier to judge than the
generated videos. Raters agree with each other on 59\% of pairwise
comparisons for scenario realization (Krippendorff's $\alpha=0.39$) and 56\%
for physical plausibility ($\alpha=0.28$), which reflects how difficult
physical plausibility is to judge in generated videos that often do not show
the requested event.

\paragraph{By size and persistence of the score difference.}
The lack of support for the evaluator's preference is not limited to small
or unstable score differences. Of the 80 pairs, 72 differ by one point of
the raw score and 8 by two or more; the majority judgments are 39 same, 2
for the higher-scored video, 3 for the other video, and 28 without a
majority for the one-point pairs, and 2, 0, 0, and 6 for the larger
differences. Persistence is judged from a second scoring of the same videos
by the same evaluator: the rescored VideoPhy-2 scores of
Appendix~\ref{sec:ps-app-pinned} classifies all 40 VideoPhy-2 pairs, of
which 37 keep the sign of their score difference, and the GPT-4o repeats of
Appendix~\ref{sec:ps-app-repeat} cover 14 of the 40 PhyGenBench pairs, of
which 9 keep it. The 46 persistent pairs receive 22 same, 1 for the
higher-scored video, 1 for the other video, and 22 without a majority; the
8 non-persistent pairs 4, 0, 0, and 4.

\section{Prompts versus Generation Seeds}
\label{sec:ps-app-seed}

The crossed experiment of Section~\ref{sec:ps-seed-results} uses five
VideoPhy-2 scenarios drawn uniformly at random from the 13 scenarios without
a flagged prompt, the six prompts of each scenario, and seeds
101--105 shared by all prompts, scenarios, and both models (300 videos, all
generated and scored; one Wan2.1-14B generation failed for a technical
reason and was regenerated with the same seed). Scenarios are weighted
equally, and intervals resample whole scenario tables (10,000 draws), so
they describe the variation over scenarios; the tests of
Appendix~\ref{sec:ps-app-seed-tests} treat the seeds as random blocks. The
allocation comparison enumerates all possible draws
of each strategy from the $6\times5$ table of a scenario, with the mean of
that table as the target.

Table~\ref{tab:ps-seed} summarizes the experiment. The seed effect is
slightly larger than the prompt effect in both models, but the paired
intervals of the difference include zero ($-0.9$ $[-4.4, 2.3]$ for
CogVideoX-5B and $-1.3$ $[-3.0, 0.0]$ for Wan2.1-14B), and individual
differences are almost always a single point on the 1--5 scale for both
factors. After seed averaging, the score of at least one rewrite differs from
that of the original in five of five and three of five scenarios, and no
rewrite is better or worse than the original in all five seeds. In the
allocation comparison, five prompts with five distinct seeds estimate the PC
score with an RMSE of 3.8\% for CogVideoX-5B against 5.3\% for one prompt
with five seeds, a paired difference of $-1.5$ $[-2.8, -0.2]$; for
Wan2.1-14B the two allocations give 1.97\% and 2.03\%, a difference of
$-0.06$ $[-0.37, 0.19]$, which is not resolved. Spending all five
generations on prompts or all on seeds gives similar errors for CogVideoX-5B
(5.6\% and 5.3\%), and for Wan2.1-14B the difference of 1.2 $[0.0, 2.6]$
between five prompts at one seed and one prompt at five seeds is not
resolved either. On the official joint decision, the pass outcome is
constant within most scenarios (passes out of 30 videos per scenario: 0, 0,
0, 29, and 12 for CogVideoX-5B and 0, 0, 1, 30, and 30 for Wan2.1-14B), and
no allocation difference is resolved for either model; the joint variation
of CogVideoX-5B comes almost entirely from near-uniform videos
(Appendix~\ref{sec:ps-app-near-uniform}). The mean absolute change of the
joint pass indicator between prompts at the same seed, between seeds at the
same prompt, and between the original and a rewrite after seed averaging is
9.9, 8.0, and 7.2 percentage points for CogVideoX-5B and 1.3, 1.3, and 0.8
for Wan2.1-14B.

\begin{table}[!htb]
\centering
\scriptsize
\caption{Prompts versus generation seeds on VideoPhy-2 (five scenarios, six
prompts, five seeds per model). Left: mean absolute change of the PC score,
in percent of the score range, between two prompts at the same seed, between
two seeds at the same prompt, and between the original prompt and a rewrite
after averaging over the five seeds; brackets are 95\% bootstrap intervals
over scenarios. Right: root-mean-square error of four ways of spending the
generations of a scenario when estimating its mean score over all prompts
and seeds; each five-video allocation uses five generations, and ``5
prompts, 5 seeds'' pairs five distinct prompts with five distinct seeds
(five videos, not 25).}
\label{tab:ps-seed}
\resizebox{\linewidth}{!}{%
\begin{tabular}{l@{\hspace{6pt}}rrr@{\hspace{10pt}}rrrr}
\toprule
& \multicolumn{3}{c}{Mean absolute change of PC (\%)} & \multicolumn{4}{c}{Estimation error (RMSE, \%)} \\
\cmidrule(lr){2-4}\cmidrule(lr){5-8}
Model & Prompts, same seed & Seeds, same prompt & After seed averaging & 1 video & 5 prompts, 1 seed & 1 prompt, 5 seeds & 5 prompts, 5 seeds \\
\midrule
CogVideoX-5B & 7.5 [5.6, 9.7] & 8.3 [5.7, 11.3] & 5.6 [4.0, 7.2] & 10.9 & 5.6 & 5.3 & \textbf{3.8} \\
Wan2.1-14B & 3.2 [0.7, 5.7] & 4.5 [0.7, 8.3] & 2.4 [0.4, 4.4] & 5.5 & 3.2 & 2.0 & \textbf{2.0} \\
\bottomrule
\end{tabular}}
\end{table}

Table~\ref{tab:ps-app-seed-scenarios} gives the per-scenario effects. Which
factor is larger depends on the scenario, and for Wan2.1-14B two scenarios
receive the same PC score for all 30 videos. A two-way decomposition of each
table assigns 25\% of the sum of squares to prompts, 25\% to seeds, and
50\% to the residual for CogVideoX-5B, and 14\%, 30\%, and 55\% for
Wan2.1-14B (scenarios with constant scores excluded); with one video per
cell, the residual combines the prompt--seed interaction with any remaining
generation and evaluation variation.

\begin{table}[!htb]
\centering
\small
\caption{Mean absolute change of the PC score (percent of the score range)
between prompts at a fixed seed and between seeds at a fixed prompt, by
scenario.}
\label{tab:ps-app-seed-scenarios}
\begin{tabular}{lrrrr}
\toprule
& \multicolumn{2}{c}{CogVideoX-5B} & \multicolumn{2}{c}{Wan2.1-14B} \\
\cmidrule(lr){2-3}\cmidrule(lr){4-5}
Scenario & Prompts & Seeds & Prompts & Seeds \\
\midrule
Climber falling on a rope & 11.0 & 6.7 & 6.0 & 8.3 \\
Javelin landing in mud & 9.3 & 10.8 & 6.7 & 10.8 \\
Toothpaste squeezed from a tube & 6.0 & 5.8 & 3.3 & 3.3 \\
Paint roller on a wall & 6.0 & 13.3 & 0.0 & 0.0 \\
Syrup poured on a pancake & 5.0 & 5.0 & 0.0 & 0.0 \\
\midrule
Mean & 7.5 & 8.3 & 3.2 & 4.5 \\
\bottomrule
\end{tabular}
\end{table}

\begin{figure}[!htb]
\centering
\includegraphics[width=0.99\linewidth]{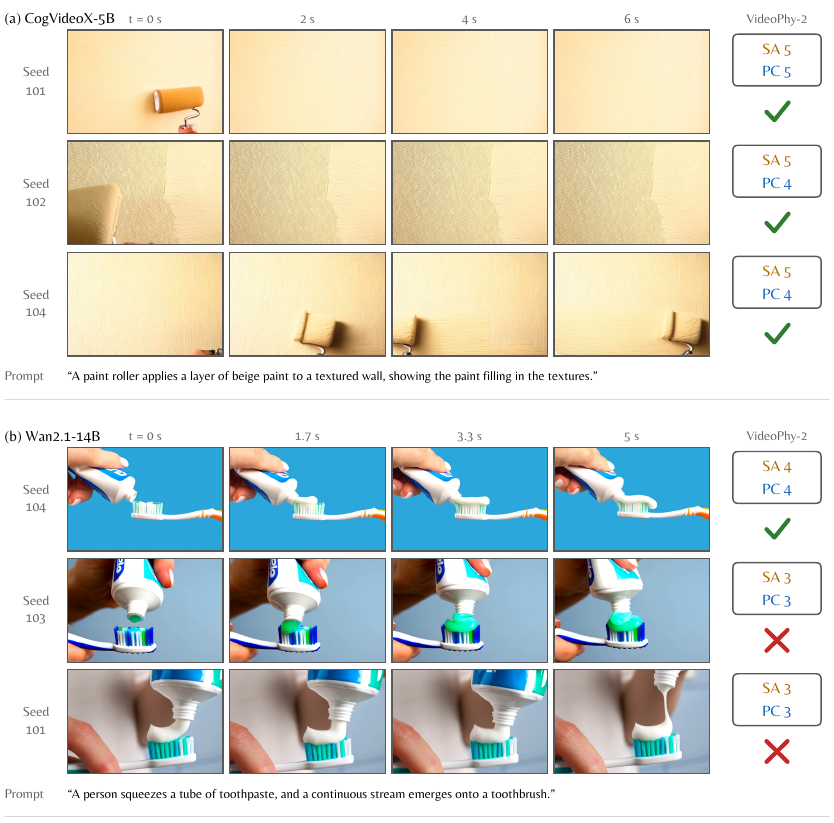}
\caption{Same prompt, different generation seeds. (a) CogVideoX-5B: three
seeds yield comparable videos of a paint roller on a textured wall with
identical SA scores, but the PC score differs. (b) Wan2.1-14B: three seeds
yield comparable videos of toothpaste squeezed onto a toothbrush, but the
scores differ and the official decision changes from pass to fail. Frames
are sampled at equal intervals and cropped identically; the prompt is one
of the validated rewrites of the scenario.}
\label{fig:ps-app-seed-examples}
\end{figure}

\paragraph{Examples.}
Figure~\ref{fig:ps-app-seed-examples} shows, for each model, three videos
generated from the same prompt with different seeds. For CogVideoX-5B, all
three show a paint roller covering a textured wall and receive the maximum
SA score, yet the PC score is 5 for one seed and 4 for the other two; the
highest PC score goes to the video in which the roller leaves the frame
early and the wall is static for most of the clip. For Wan2.1-14B, all three
videos show toothpaste being squeezed onto a toothbrush in a continuous
stream, yet one seed receives PC and SA scores of 4 and passes, while the
other two receive 3 and fail. Neither case exhibits an apparent difference
in the physical plausibility of the depicted event that would account for
the different scores, which suggests that part of the seed effect, like
part of the prompt effect, reflects the evaluator's response to the
appearance of a video. These examples were selected for illustration
among prompts whose PC score differs across seeds (the largest difference
observed in this experiment is one point) after excluding the near-uniform
videos of Appendix~\ref{sec:ps-app-near-uniform}; the human study of
Section~\ref{sec:ps-attribution-results} addresses the same question
systematically for the prompt effect.

\subsection{Seed-Aware Tests of the Prompt Effect}
\label{sec:ps-app-seed-tests}

For CogVideoX-5B the prompt changes the expected PC score beyond seed
variation, for Wan2.1-14B it does not, and for neither model does the
original prompt differ systematically from its rewrites
(Table~\ref{tab:ps-app-seed-tests}). The crossed experiment gives, per
model and scenario, a $6\times5$ table of prompts and seeds with one video
per cell, so the prompt--seed interaction is part of the error term of every
test. The prompt main effect is tested by permuting the prompt labels
independently within each seed (20,000 permutations), with the variance of
the six prompt means as the statistic; the null hypothesis is no prompt
main effect with arbitrary seed effects. The per-scenario statistics are
summed for a stratified test over the five scenarios, and a Friedman test
with seeds as blocks gives the same picture. The original prompt is compared
with its rewrites by the seed-paired difference between its score and the
mean of its five rewrites, with a seed bootstrap interval (10,000 draws),
and by exact label tests in which each of the six prompts in turn plays the
role of the original. Variance components for prompt, seed, and residual
come from a two-way decomposition with scenario means removed, with
two-level bootstrap intervals (5,000 draws).

\begin{table}[!htb]
\centering
\small
\caption{Seed-aware tests of the prompt effect on the PC score. Stratified
$p$ is the within-seed permutation test of the prompt main effect pooled
over the five scenarios; Scenarios counts scenarios with $p<0.05$ on their
own. Standard deviations are in percent of the score range with 95\%
bootstrap intervals; the residual includes the prompt--seed interaction.
The last column is the seed-averaged difference between the original prompt
and the mean of its rewrites, with a 95\% seed bootstrap interval.}
\label{tab:ps-app-seed-tests}
\resizebox{\linewidth}{!}{%
\begin{tabular}{@{}lcccccc@{}}
\toprule
Model & Stratified $p$ & Scenarios & Prompt SD & Seed SD & Residual SD & Original $-$ rewrites \\
\midrule
CogVideoX-5B & 0.004 & 1 of 5 & 4.5 [2.1, 8.2] & 5.4 [2.6, 8.1] & 9.1 [4.9, 9.7] & $-1.6$ [$-3.4$, 0.0] \\
Wan2.1-14B & 0.53 & 0 of 5 & 0.9 [0.0, 4.9] & 4.1 [0.0, 6.7] & 6.3 [3.2, 6.6] & $-0.8$ [$-2.8$, 1.8] \\
\bottomrule
\end{tabular}}
\end{table}

For CogVideoX-5B, the stratified permutation test rejects the absence of a
prompt effect ($p=0.004$); the climber scenario has $p<0.05$ on its own, and
the effect remains when the near-uniform videos of
Appendix~\ref{sec:ps-app-near-uniform} are removed ($p<0.0001$). The prompt
standard deviation is 4.5\% of the score range, 15\% of the variance, against
5.4\% for the seed (22\%) and 9.1\% for the residual (62\%). For Wan2.1-14B,
the stratified test gives $p=0.53$, no scenario has $p<0.05$, two scenarios
are constant over all 30 videos, and the prompt standard deviation is 0.9\%
of the range, so its differences between seed-averaged scores are within
seed variation. The pooled seed-paired difference between the original
prompt and its rewrites is $-1.6$\% [$-3.4$, 0.0] of the range for
CogVideoX-5B and $-0.8$\% [$-2.8$, 1.8] for Wan2.1-14B, and the original is
no more different from the rewrites than any rewrite is from the others
(label tests, $p$ from 0.35 to 0.82). On the joint decision, which is
constant in most scenarios, the one prompt effect (CogVideoX-5B, syrup
scenario, $p=0.005$) is the near-uniform failure: all 17 flagged videos
fail, 12 of the 13 unflagged videos pass, and the one rewrite that never
produced a near-uniform video passes at all five seeds.

\subsection{Further Scenarios and a Third Model}
\label{sec:ps-app-seed-extension}

\paragraph{Design.}
The extension of Section~\ref{sec:ps-seed-results} uses ten VideoPhy-2
scenarios: the five of the crossed experiment and five drawn uniformly at
random from the eight remaining scenarios without a flagged prompt. The
original prompt of each is generated with seeds 101--105 by Wan2.1-14B,
CogVideoX-5B, and SDXL+SVD-XT with the settings of the main study and scored
with the same evaluator, 50 videos per model. The 25 videos of Wan2.1-14B
and of CogVideoX-5B on the first five scenarios are those of the crossed
experiment, and 100 videos are new. One video of the crossed experiment was
generated again with each of these two models as a check and is identical to
the earlier one.

\paragraph{The seed effect on new scenarios.}
The seed effect is present on the new scenarios and for the third model, at
6.0\% to 11.0\% of the score range (Table~\ref{tab:ps-app-seed-extension}),
and its mean over the three models is the same on the new scenarios as on
the earlier ones (8.0\% and 7.7\%). For Wan2.1-14B it is larger on the new
scenarios, where the five seeds disagree on the pass decision in 4 of 5
scenarios.

\begin{table}[!htb]
\centering
\small
\caption{Seed effect for the original prompt: mean absolute change of the PC
score between two seeds, in percent of the score range, with the number of
the five scenarios in which the seeds disagree on the pass decision in
parentheses. The last column gives, for comparison, the mean absolute change
between two of the six prompts in the main study on the same ten scenarios.}
\label{tab:ps-app-seed-extension}
\begin{tabular}{@{}lrrrr@{}}
\toprule
& \multicolumn{3}{c}{Between two seeds} & Between two prompts \\
\cmidrule(lr){2-4}\cmidrule(l){5-5}
Model & Five earlier scenarios & Five new scenarios & All ten & All ten \\
\midrule
Wan2.1-14B & 6.0 (0) & 11.0 (4) & 8.5 & 8.5 \\
CogVideoX-5B & 9.0 (1) & 7.0 (1) & 8.0 & 11.7 \\
SDXL+SVD-XT & 8.0 (1) & 6.0 (2) & 7.0 & 9.2 \\
\bottomrule
\end{tabular}
\end{table}

\paragraph{Prompts or seeds.}
We compare $K$ prompts with $K$ seeds of the original prompt by the agreement
of the resulting ranking with the human ranking, as in
Appendix~\ref{sec:ps-app-budget}. An evaluation draws, for each of the ten
scenarios, $K$ videos with replacement, either from the six prompts of the
main study (one video per prompt) or from the five seeds of the original
prompt; all evaluations are counted. On these ten scenarios the raters rank
the models as on all 15 (Wan2.1-14B over CogVideoX-5B in 60 against 53
judgments, over SDXL+SVD-XT in 85 against 32, and CogVideoX-5B over
SDXL+SVD-XT in 87 against 29). Over all six prompts, Wan2.1-14B passes
29, CogVideoX-5B 28, and SDXL+SVD-XT 27 of 60 videos;
over the five seeds of the original prompt, they pass 23, 26, and 21 of 50.

\begin{table}[!htb]
\centering
\small
\caption{$K$ prompts against $K$ seeds of the original prompt on ten
VideoPhy-2 scenarios: share of evaluations whose ranking equals the human
ranking, and share that order each model pair as the raters do (Wan:
Wan2.1-14B; Cog: CogVideoX-5B; SVD: SDXL+SVD-XT). The raters resolve the two
pairs with SDXL+SVD-XT.}
\label{tab:ps-app-seed-ranking}
\setlength{\tabcolsep}{5pt}
\begin{tabular}{@{}crrrrrrrr@{}}
\toprule
& \multicolumn{2}{c}{Human ranking (\%)} & \multicolumn{2}{c}{Wan $>$ Cog (\%)} & \multicolumn{2}{c}{Wan $>$ SVD (\%)} & \multicolumn{2}{c}{Cog $>$ SVD (\%)} \\
\cmidrule(lr){2-3}\cmidrule(lr){4-5}\cmidrule(lr){6-7}\cmidrule(l){8-9}
$K$ & Prompts & Seeds & Prompts & Seeds & Prompts & Seeds & Prompts & Seeds \\
\midrule
1 & 23.7 & 19.2 & 56.7 & 30.5 & 62.5 & 62.4 & 55.6 & 82.0 \\
2 & 27.7 & 18.6 & 59.3 & 23.9 & 67.9 & 68.5 & 59.3 & 91.9 \\
3 & 30.8 & 16.6 & 61.2 & 19.2 & 71.8 & 72.7 & 62.0 & 96.1 \\
4 & 33.5 & 14.4 & 62.8 & 15.7 & 74.9 & 76.1 & 64.2 & 98.0 \\
5 & 35.9 & 12.3 & 64.2 & 13.0 & 77.4 & 78.8 & 66.1 & 99.0 \\
\bottomrule
\end{tabular}
\end{table}

With more prompts, the evaluation moves toward the human ranking
(Table~\ref{tab:ps-app-seed-ranking}). With more seeds, it converges to the
ranking of the original prompt, CogVideoX-5B, Wan2.1-14B, SDXL+SVD-XT, which
differs from the human ranking in the pair of Wan2.1-14B and CogVideoX-5B
only. On the two pairs that the raters resolve, seeds order Wan2.1-14B above
SDXL+SVD-XT as often as prompts do (78.8\% and 77.4\% at $K=5$) and
CogVideoX-5B above SDXL+SVD-XT more often (99.0\% and 66.1\%). The
margins between the three models are small under both allocations, so the
comparison does not establish that one of them is better. It shows what each
does: seeds make the result of one wording exact, and prompts cover the
wordings. The seed side of the comparison uses the original prompt only.

\subsection{Maximum Physical Scores on Near-Uniform Videos}
\label{sec:ps-app-near-uniform}

\begin{figure}[!htb]
\centering
\includegraphics[width=0.99\linewidth]{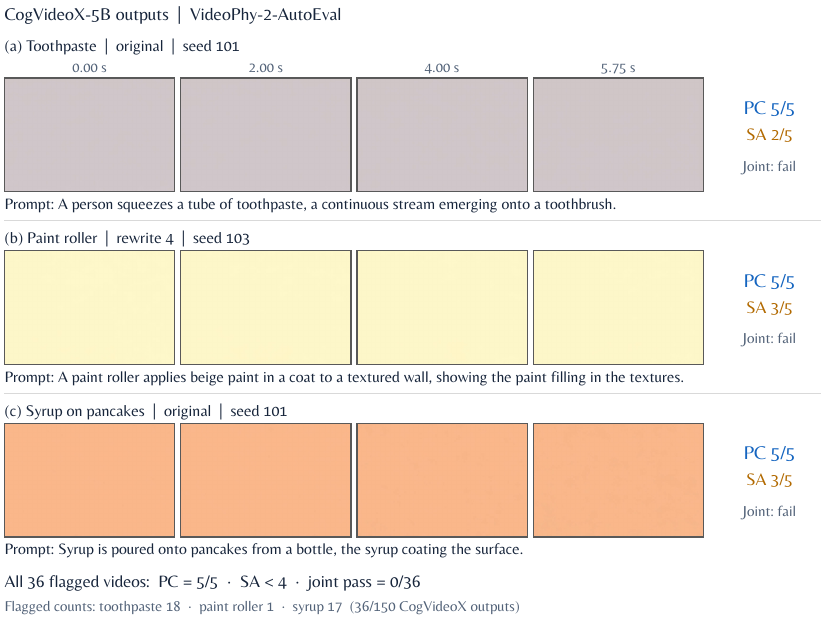}
\caption{Near-uniform CogVideoX-5B videos receive the maximum PC score from
the VideoPhy-2 evaluator. One flagged video is shown for each affected
scenario, with unprocessed frames and the prompt used for generation. PC is
5 although no event is visible; SA is below 4, so the joint decision fails.
The same holds for all 36 flagged videos.}
\label{fig:ps-app-near-uniform}
\end{figure}

Thirty-six of the 150 CogVideoX-5B videos of the seed experiment (24\%) are
nearly uniform in color and show no recognizable event: 18 in the
toothpaste scenario, 17 in the syrup scenario, and one in the paint-roller
scenario (Figure~\ref{fig:ps-app-near-uniform}). They were flagged
automatically during generation, before any scoring, as videos whose
spatial standard deviation of pixel values, averaged over channels and
frames, is below 2 on the 0--255 scale. None of the Wan2.1-14B videos is
flagged. \emph{All 36 receive the maximum PC score of 5} from the VideoPhy-2
evaluator, whose PC question does not contain the prompt, while their SA
scores are 2 or 3, so none passes the joint decision. The same rule flags
15 of the 900 videos of the main study, again all from CogVideoX-5B (nine on
VideoPhy-2 and six on PhyGenBench) and none from the other four models, so
these outputs are a property of this model rather than of one inference
environment.

The observation shows that a caption-free physical judgment can rate a video
without the requested event, or any event, as fully plausible, presumably
because nothing in it violates physics. This does not
affect the benchmark's own conclusions: VideoPhy-2 reports the joint
performance, which requires $\mathrm{SA}\geq4$ in addition to
$\mathrm{PC}\geq4$, and this criterion rejects all 36 videos. It warrants
caution when using the PC score in isolation, including our own analyses of
PC changes, which is why we report the official joint decision alongside PC
throughout.

\paragraph{Effect on the main study.} The nine flagged VideoPhy-2 videos of the main study show the same pattern:
all receive a PC score of 5 and an SA score of 2 or 3, and none passes the
joint decision. On PhyGenBench, the six flagged videos belong to one
scenario; their first two stages score 0, yet the video-level GPT-4o stage
assigns four of them its maximum score of 3, and the final score is 0 or 1.
Excluding every comparison that involves a flagged video changes the results
of Section~\ref{sec:ps-wording-results} by less than half a percentage
point: the physical score changes in 35.6\% of the remaining 360 VideoPhy-2
comparisons (35.5\% of all 375) and the decision flips in 13.1\% (13.3\%);
on PhyGenBench the corresponding values are 35.7\% and 22.7\% of 370
comparisons (35.7\% and 22.4\%).

\paragraph{Effect on the comparison of prompts and seeds.}
All videos are kept in the analyses of Section~\ref{sec:ps-seed-results},
since removing outputs by content would change the evaluated population.
Table~\ref{tab:ps-app-near-uniform-filter} repeats the comparison using only
pairs in which neither video is flagged. Both effects remain, and they
increase for CogVideoX-5B, because pairs of flagged videos always tie at the
maximum score and thereby hide variation. The order of the two effects
reverses for CogVideoX-5B, which confirms that neither factor consistently
dominates. The filtered design is unbalanced (only 7 of the 60 seed pairs of
the toothpaste scenario remain), so these values complement rather than
replace the full analysis.

\begin{table}[!htb]
\centering
\small
\caption{Prompt and seed effects with and without near-uniform videos: mean
absolute change of the PC score in percent of the score range, with equal
scenario weights. A pair is retained only if neither video is flagged.}
\label{tab:ps-app-near-uniform-filter}
\begin{tabular}{llrrr}
\toprule
Model & Varied factor & All pairs & Unflagged pairs & Retained pairs \\
\midrule
CogVideoX-5B & Prompt & 7.5 & 10.4 & 264/375 \\
 & Seed & 8.3 & 9.0 & 197/300 \\
Wan2.1-14B & Prompt & 3.2 & 3.2 & 375/375 \\
 & Seed & 4.5 & 4.5 & 300/300 \\
\bottomrule
\end{tabular}
\end{table}

\end{document}